\ifdefined\pdfminorversion\pdfminorversion=7\relax\fi
\RequirePackage{fix-cm}
\documentclass[twocolumn]{svjour3}
\smartqed
\usepackage[T1]{fontenc}
\usepackage[utf8]{inputenc}
\usepackage{lmodern}
\usepackage{microtype}
\usepackage[hidelinks,colorlinks=true]{hyperref}
\usepackage{graphicx,url}
\usepackage{stfloats}
\usepackage{capt-of}
\usepackage{amsmath,amssymb,booktabs,array}
\usepackage[table]{xcolor}
\makeatletter
\g@addto@macro\UrlBreaks{\do\-}
\makeatother
\definecolor{TableHeader}{HTML}{F2F2F2}
\definecolor{TableGroup}{HTML}{F2F2F2}
\definecolor{TableInk}{HTML}{000000}
\definecolor{TableStripe}{HTML}{F5F5F5}
\definecolor{TableTeal}{HTML}{000000}
\definecolor{TableAmber}{HTML}{000000}
\newcommand{\coverageMark}[2]{{\color[HTML]{#1}\usefont{U}{pzd}{m}{n}\char#2\relax}}
\newcommand{\covered}{\coverageMark{06865D}{51}}
\newcommand{\unassigned}{\textcolor[HTML]{595959}{\textendash}}

\usepackage[authoryear,round]{natbib}
\makeatletter
\newcommand{\tableciteyear}[1]{%
  \begingroup
  \let\table@parse\NAT@parse
  \def\NAT@parse##1{\table@parse{##1}\let\NAT@date\NAT@year}%
  \citeyear{#1}%
  \endgroup}
\makeatother
\newcolumntype{L}[1]{>{\raggedright\arraybackslash}p{#1}}
\newcommand{\doi}[1]{\url{https://doi.org/#1}}

\journalname{International Journal of Computer Vision}
\begin{document}
\sloppy
\title{Code2Anything: Agent Harness and World Model Co-Evolution}
\titlerunning{Code2Anything: Agent Harness and World Model Co-Evolution}

\author{Ziyang Xu$^*$\and
       Wei Wu$^*$\and
       Zeyu Zhang$^{*\dag}$\and
       Ling Shao\and
       Hao Tang$^{\ddag}$
}

\authorrunning{Ziyang Xu, Wei Wu, Zeyu Zhang, Ling Shao, and Hao Tang}

\institute{%
$^*$Equal contribution. $^\dag$Project lead.\\
$^\ddag$Corresponding author: bjdxtanghao@gmail.com.\\
\\
Ziyang Xu \and Wei Wu \and Zeyu Zhang \and Hao Tang \at
School of Computer Science, Peking University, Beijing 100871, China
\and
Ling Shao \at with the UCAS-Terminus AI Lab, University of Chinese Academy of Sciences, Beijing 101408, China.
}

\newsavebox{\teaserbox}
\begin{lrbox}{\teaserbox}\begin{minipage}{\textwidth}
\centering
\includegraphics[width=.88\textwidth]{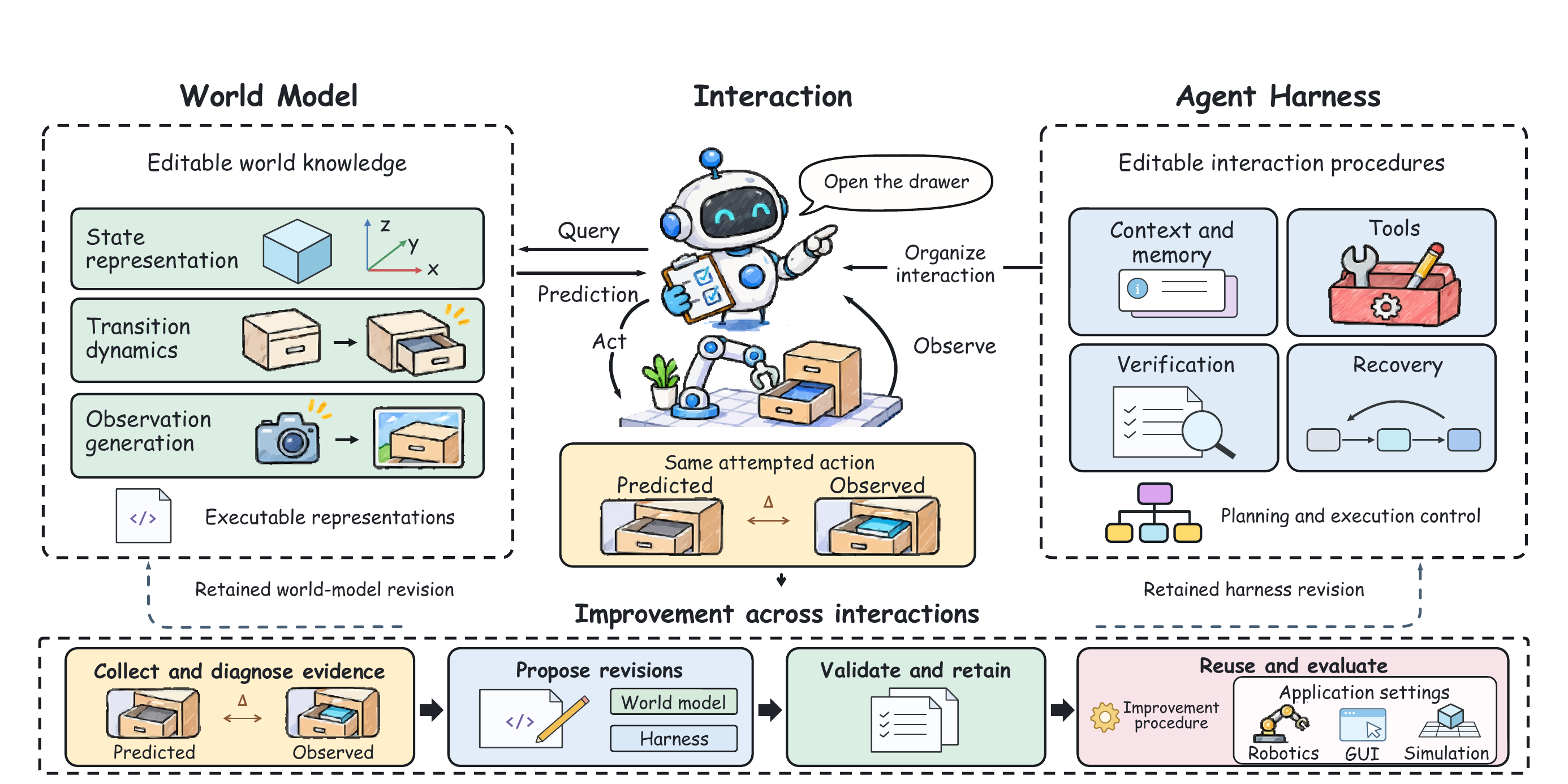}
\captionof{figure}{Code2Anything overview. Executable representations encode world knowledge, while the agent harness organizes interaction through context, tools, execution control, verification, and recovery. In the illustrative drawer-opening task, the agent compares a predicted outcome with the observation from the same attempted action. A discrepancy provides evidence for diagnosis and may prompt a revision to the world model or harness. Dashed arrows show how validated revisions can be retained in the corresponding component and reused and evaluated in later interactions.}
\label{fig:interaction-retention}
\end{minipage}\end{lrbox}
\date{}

\makeatletter
\let\originalmaketitle\@maketitle
\def\@maketitle{%
    \originalmaketitle
    \par\noindent
    \usebox{\teaserbox}
    \par\vspace{4mm}
}
\makeatother

\setlength{\headerboxheight}{0pt}
\maketitle

\enlargethispage{\baselineskip}
\begin{abstract}
When observations diverge from predictions, an agent must determine what to revise in its world model or in the procedures that govern how it observes and acts. In Code2Anything, we examine how executable world models and agent harnesses co-evolve through successive rounds of interaction and revision. Executable code can predict state transitions, construct environments, and generate observations. Agent harnesses use these capabilities to plan actions, execute them, and collect feedback. Retained changes to the world model guide later actions, while retained changes to the harness shape the evidence used to test and revise the model. We compare systems by what they revise, from world models and policies to harnesses and improvement procedures, and by how they retain those changes in external memory, learned parameters, or executable code. Reusing a skill brings a learned solution to a new task, while revising the procedure that produced it changes how the agent learns from later experience. Predicted transitions can be checked against independent observations, constructed environments against behavioral specifications, and retained procedures through their performance on later tasks. Whether changing how the harness collects evidence improves subsequent model revisions and decisions remains open. Comparing joint revision with model-only and harness-only updates on the same tasks under matched budgets would clarify the benefit of updating both. A longer-term question is whether recursive self-improvement can sustain this co-evolution across tasks as agents learn to revise the very procedures they use to propose and test changes to their world models and harnesses.
\href{https://github.com/AIGeeksGroup/Code2Anything}{Code} \&
\href{https://aigeeksgroup.github.io/Code2Anything}{Website}.
\par\setlength{\medskipamount}{16pt}\setlength{\parskip}{0pt}
\end{abstract}

\begingroup
\flushbottom
\makeatletter
\renewcommand{\paragraph}{\@startsection{paragraph}{4}{\z@}%
  {\z@}{\z@}{\normalsize\itshape}}
\renewcommand{\subsection}{\@startsection{subsection}{2}{\z@}%
  {-12pt plus -2pt minus -2pt}{5pt}{\normalsize\upshape}}
\makeatother

\section{Introduction}
\label{sec:intro}

\subsection{Motivation}

A robot reaches for a drawer handle and attempts to pull it open. When the drawer stays closed, what should the robot change? Its model of the drawer's motion may be wrong, or the gripper may have missed the handle. A view of the gripper at the moment of contact would help distinguish these explanations. The final position of the drawer alone leaves the cause of failure unresolved. As illustrated in Figure~\ref{fig:interaction-retention}, this evidence can guide a revision to the world model that predicts action consequences or to the harness that selects observations, executes actions, and checks their outcomes.

Executable code gives the agent a way to inspect both sides of this interaction. A scene program can expose the position of the handle, a transition rule can predict what happens when the robot pulls, and a control procedure can connect a camera observation to a gripper command. Similar uses of code appear in scene construction~\citep{arxiv240301248,arxiv260211757}, programmatic world models~\citep{tang2024worldcoder,arxiv250510819}, GUI prediction~\citep{arxiv260209856}, and embodied policies~\citep{liang2023policies,arxiv220911302}. In each case the program can be executed and its intermediate states inspected. What counts as evidence for a revision depends on the role that program plays.

Code turns a generated scene into an interactive world by defining how its objects respond to actions. If a program defines a simulated drawer, pulling its handle in the simulation tests whether it opens as specified. If the same program predicts how an existing drawer moves, the test is whether an observed pull produces the motion the program predicts. SceneSmith and Code2Games use code to construct indoor scenes and interactive games~\citep{arxiv260209153,arxiv261005033}. Hybrid world models can use code to govern state transitions and a learned renderer to produce observations~\citep{chen2026codeworld,arxiv260926458,arxiv260910540}. WorldCoder, TheoryCoder, and OneLife infer executable dynamics from observed transitions~\citep{tang2024worldcoder,arxiv250320124,arxiv251012088}. For a graphical interface, a program can render a plausible screen after a click. Planning from that prediction requires checking whether the application reaches the depicted state and which actions are then available.

The harness selects views, assembles context, exposes tools, and records outcomes to distinguish prediction errors from execution failures~\citep{yao2023react,arxiv240201030,yang2024sweagent}. VIGA acquires additional views before editing a scene, whereas ASPIRE records observations around individual perception and control calls~\citep{arxiv260111109,arxiv260700272}. For the drawer task, a successful return from the gripper command tells the agent less than a record of whether the gripper made contact. A harness that records contact gives the robot a way to distinguish a missed grasp from an error in its prediction of drawer motion.

The drawer illustrates how the world model and its harness can co-evolve across attempts. Suppose the harness retains a check that records whether the gripper stays engaged throughout a pull. If repeated pulls with a secure grasp show the drawer sliding along a different axis than predicted, the robot can revise its estimate of that axis in the world model. On its next attempt, it pulls along the revised axis and uses the retained check to interpret the resulting motion. What carries over differs across systems. Voyager retains executable skills, Self-Harness retains validated edits to its harness, and Hyperagents can revise the procedure that proposes future edits~\citep{wang2023voyager,selfharness2026,arxiv260319461}. A saved grasp can be repeated. A contact check can help diagnose a different failure. Revising the procedure that proposes and tests such checks can change how the robot learns from later failures.

\begin{figure*}[t]
\centering
\includegraphics[width=\textwidth]{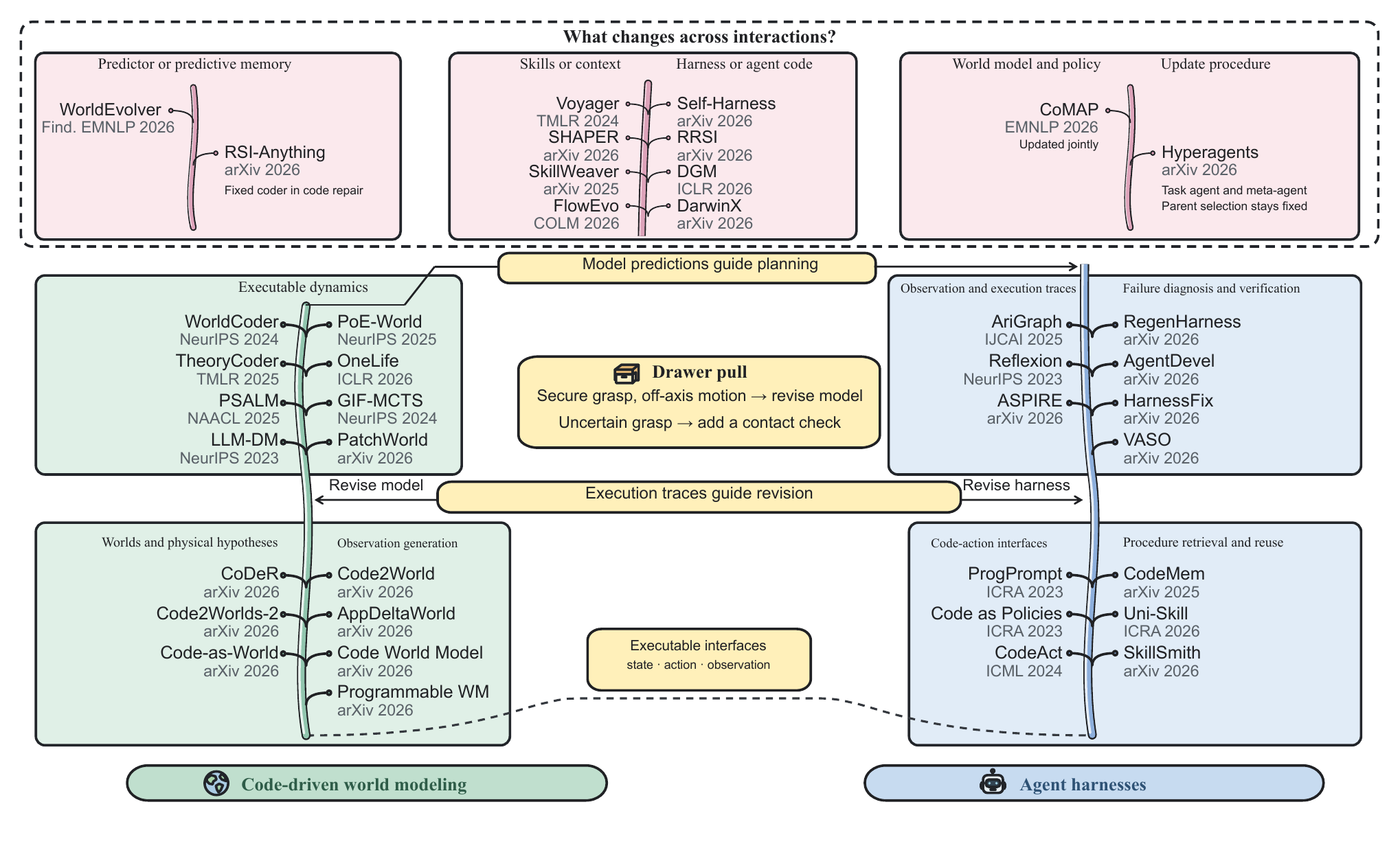}
\caption{Research landscape of code-driven world modeling and agent harnesses. The green and blue branches group world-model and harness components by function, while the pink panels group studies by what is updated across interactions. Model predictions guide action selection, and execution traces help determine whether to revise the world model or the harness. Years refer to the cited publication or arXiv version.}
\label{fig:world-roles}
\end{figure*}

Does revising both components improve later decisions more than revising either alone? In the drawer task, the robot could try the revised pulling direction with its original harness. It could also keep the old motion rule and use the new contact check to decide when to regrasp. WorldEvolver retains corrections around frozen weights, whereas CoMAP updates both the world model and the policy~\citep{zhang2026worldevolver,liu2026comap}. These studies show how changes to memory or policy affect decisions. The question for a revised harness is whether the observations it collects improve the next model revision. In code repair, RSI-Anything isolates predictor adaptation by fixing the coder and the number of candidates~\citep{arxiv261013912}. A test of joint revision needs both single-component comparisons on the same later tasks, with matched feedback and compute budgets~\citep{arxiv260712227,arxiv260530621}.

\subsection{Contributions and Positioning}

World-model surveys organize representations by what they predict and how they support planning~\citep{arxiv241114499,arxiv240503520}. Surveys of agent harnesses and self-evolving agents examine execution and the components that feedback can change~\citep{arxiv260518747,arxiv250721046}. We link these questions by comparing a prediction with the outcome of the action actually executed.

We group systems by mechanism in Figure~\ref{fig:world-roles}. A transition program can appear both as a predictor, tested against observations, and as a source of planner feedback, tested through later decisions.

The drawer also illustrates what might transfer. A saved grasp routine depends on the gripper's control interface. A contact check may help diagnose failures on another drawer. If a different gripper hides the contact point, the harder question is whether the robot can use what it learned to devise a new check. We return to that question in Section~\ref{sec:limitations}.

We make three contributions.

\begin{itemize}
\renewcommand{\labelitemi}{\textbullet}
\item We characterize co-evolution through retained changes on both sides, tracing how model revisions guide later actions and how harness revisions shape the evidence used to test the model.
\item We compare which component each system revises, what feedback guides the change, and what knowledge or procedure it retains for later tasks.
\item Existing studies isolate gains from predictor updates. We show how to compare joint revision with each single-component update on later tasks under matched budgets.
\end{itemize}

\section{Problem Formulation}
\label{sec:foundations}

\subsection{Executable Worlds and Agent Harnesses}

A world model predicts action consequences from an environment representation. World Models learns a compressed representation for control, and DreamerV3 trains a policy on imagined futures~\citep{ha2018world,hafner2023dreamer}. Both must preserve distinctions relevant to control even when they discard visual detail.

Code can play three roles in such a system. WorldCoder predicts state transitions from executable rules~\citep{tang2024worldcoder}. SceneCraft constructs scenes from programs~\citep{arxiv240301248}. Code2World renders a predicted GUI state as a screen~\citep{arxiv260209856}. We use code-driven world modeling for these related roles. A constructed world can be tested against its specification. A prediction about an existing world needs an independent observation, and a rendered screen must show the consequences relevant to the next action.

\begin{table}[t]
\caption{Comparison with related surveys.}
\label{tab:neighboring-surveys}
\centering\footnotesize
\setlength{\tabcolsep}{2.5pt}
\renewcommand{\arraystretch}{1.05}
\begin{tabular*}{\columnwidth}{@{\extracolsep{\fill}}lcL{\dimexpr\columnwidth-8.6em-4\tabcolsep\relax}@{}}
\toprule
\textbf{Survey} & \textbf{Year} & \textbf{Scope} \\
\midrule
\citeauthor{arxiv240503520} & \tableciteyear{arxiv240503520} & General world models \\
\citeauthor{arxiv241114499} & \tableciteyear{arxiv241114499} & World understanding and prediction \\
\citeauthor{arxiv250111260} & \tableciteyear{arxiv250111260} & World models for driving \\
\citeauthor{arxiv251016732} & \tableciteyear{arxiv251016732} & World models for embodied AI \\
\citeauthor{arxiv251102097} & \tableciteyear{arxiv251102097} & Robotic manipulation \\
\citeauthor{arxiv250721046} & \tableciteyear{arxiv250721046} & Self-evolving agents \\
\citeauthor{arxiv250505474} & \tableciteyear{arxiv250505474} & 3D scene generation \\
\citeauthor{arxiv261040191} & \tableciteyear{arxiv261040191} & Agentic video generation, world models, and recursive improvement \\
\citeauthor{arxiv260500080} & \tableciteyear{arxiv260500080} & World models for robot learning \\
\citeauthor{arxiv260601164} & \tableciteyear{arxiv260601164} & Interactive video worlds \\
\citeauthor{arxiv260107823} & \tableciteyear{arxiv260107823} & Video world models for robotics \\
\citeauthor{arxiv260518747} & \tableciteyear{arxiv260518747} & Code as agent harness \\
\citeauthor{arxiv260802713} & \tableciteyear{arxiv260802713} & World feedback for agents \\
\citeauthor{yang2026geometry} & \tableciteyear{yang2026geometry} & Geometry-consistent video worlds \\
\citeauthor{arxiv260422748} & \tableciteyear{arxiv260422748} & Agentic world modeling \\
\midrule
\textbf{This survey} & \textbf{2026} & \textbf{Co-evolution of executable worlds and agent harnesses} \\
\bottomrule
\end{tabular*}
\end{table}

An executable world $W=\operatorname{Run}_{e}(P,\gamma)$ is the result of running program $P$ in runtime $e$ with configuration $\gamma$. A symbolic interpreter applies action effects directly. A physics engine integrates motion from masses and constraints supplied by the program. When a predicted trajectory disagrees with observation, the repair may belong in an action rule, a physical parameter, or the integrator.

To test whether a locked drawer stays closed in $W$, lock it, apply a pull, and record the state $s_t$ at each step. The trace $\tau_W$ satisfies requirement $\varphi$ when
\[
  \tau_W \models \varphi
  \quad\Longleftrightarrow\quad
  \operatorname{closed}(s_t) \text{ for all } t=0,\ldots,T.
\]
Testing the same program as a predictor requires observing a physical drawer under the same lock condition and pull. Repeating the pull with the lock released distinguishes a lock rule from one that keeps the drawer closed under every pull.

An object can leave the camera's field of view yet remain in the world state. Conversely, a renderer can depict an event the program never executed. Hybrid models expose both state and appearance~\citep{chen2026codeworld,arxiv260926458,arxiv260910540}.

Following \citet{arxiv261040191}, we use agent harness for the runtime that prepares the policy's context, exposes tools, keeps interaction records, and routes execution feedback. ReAct interleaves reasoning and actions with observations~\citep{yao2023react}. CodeAct exposes Python as an action interface~\citep{arxiv240201030}, and SWE-agent specializes the interface for navigation, editing, and testing~\citep{yang2024sweagent}.

A single memory store can hold a transition rule for predicting an outcome and a recovery procedure for responding to failure.

\subsection{Relationship to Existing Surveys}

We compare the scope of this review with earlier surveys of world models and agent harnesses in Table~\ref{tab:neighboring-surveys}. \citet{arxiv261040191} describe hybrid systems in which a program maintains state and a video model renders it. Consider a rendered view in which a drawer stays closed after a pull. Inspecting the program state can reveal a rendering error. If the program itself predicts no motion, contact and displacement distinguish two causes. A missed grasp calls for checking execution, while movement after a verified grasp contradicts the predicted transition. We trace the outcome of the executed action to the component that needs revision, then ask how to isolate the value of retaining that change.

\subsection{Interaction Traces and Retained Updates}
\label{sec:framework}

The harness determines what the policy can see and do at each step. Following \citet{arxiv261040191}, we distinguish runtime decisions from retained updates. In the notation of Table~\ref{tab:notation}, $t$ indexes steps within an episode and $k$ indexes revision rounds. Given goal $g$, operational record $m_t$, and observation $o_t$, one step under harness $H_k$ takes the form
\begin{equation}
\begin{aligned}
  (x_t,\mathcal{A}_t) &= \operatorname{Prepare}_{H_k}(g,m_t,o_t),\\
  a_t &\sim \pi(\cdot\mid x_t,\mathcal{A}_t),\\
  m_{t+1} &= \operatorname{Record}_{H_k}(m_t,a_t,o_{t+1},f_t).
\end{aligned}
\label{eq:harness-step}
\end{equation}
The policy $\pi$ chooses from $\mathcal{A}_t$ using context $x_t$. The harness records the subsequent observation $o_{t+1}$ and feedback $f_t$. A new view can guide a retry within the same episode under $H_k$.

Starting from $o_0$, the harness records the following trace over $T$ steps.
\[
  \tau = (o_0, a_0, f_0, o_1, \ldots, a_{T-1}, f_{T-1}, o_T).
\]
The collection $D_k$ holds the evidence gathered in revision round $k$. A contact check learned from one trace can guide later tasks. Other retained changes include skills and edits to the revision procedure itself~\citep{wang2023voyager,selfharness2026,arxiv260319461}.

\begin{table}[t]
\caption{Notation for world models, agent interaction, and revision.}
\label{tab:notation}
\centering\footnotesize
\setlength{\tabcolsep}{3pt}
\renewcommand{\arraystretch}{1.05}
\begin{tabular}{@{}L{0.24\columnwidth}L{\dimexpr0.76\columnwidth-2\tabcolsep\relax}@{}}
\toprule
\textbf{Symbol} & \textbf{Meaning} \\
\midrule
$W, P, e, \gamma$ & World, program, runtime, configuration \\
$t, T$ & Step index and episode length \\
$s_t, o_t$ & World state and agent observation \\
$g, m_t, x_t$ & Goal, harness record, policy context \\
$\pi, \mathcal A_t, a_t$ & Policy, available actions, chosen action \\
$f_t, \tau$ & Action feedback and episode trace \\
\addlinespace[2pt]
$T_\phi, O_\psi, R_\rho$ & Transition, observation, and reward models \\
$\hat s_t, \hat o_t, \hat r_t$ & Predicted state, observation, and reward \\
\addlinespace[2pt]
$k, W_k, H_k$ & Revision round, world model, harness \\
$\hat y_a$ & Predicted outcome of action $a$ \\
$D_k, C$ & Evidence for revision round $k$ and prior cases for replay \\
$U_k$ & Harness edit proposer \\
$U_k^W, U_k^H$ & World and harness edit proposers in a paired revision \\
\addlinespace[2pt]
$J_{ij}$ & Mean score for $(W_i,H_j)$ ($0$ = original, $1$ = revised) \\
$\Delta_W, \Delta_H$ & World-only and harness-only gains over $J_{00}$ \\
$I_{WH}$ & Change in harness gain from $W_0$ to $W_1$ \\
\bottomrule
\end{tabular}
\end{table}

We compare six fields: represented world or task, executable substrate, observation interface, feedback source, retained update, and evaluation target. For improvement, we additionally identify who proposes and accepts a revision and how it changes subsequent behavior.

We classify each component by the role it plays in the system, as shown in Figure~\ref{fig:world-roles}. For example, WorldCoder~\citep{tang2024worldcoder} revises the transition program its planner queries, whereas SHAPER~\citep{arxiv260811350} revises the skills and context-building procedure that guide its planner.

\subsection{Scope, Sources, and Evidence}
\label{sec:review-method}

An agent can use a new observation to retry an action within the same episode. We focus on what carries over to later interactions: a revised world model may change the outcome the agent predicts, and a revised harness may collect evidence that was missing on the first attempt. We examine executable world models, the harnesses that use them, and the procedures that retain revisions to either component. We also draw on work in perception, control, and verification when it helps explain how an agent distinguishes a prediction error from an execution failure.

We searched OpenAlex for studies on executable world models, agent harnesses, and self-improvement across interactions. We followed references to identify related work and checked arXiv and publisher records to match preprints with their published versions. We screened abstracts for relevance and consulted the full texts to verify methodological details. Each work was counted once.

Figure~\ref{fig:corpus-mechanisms} summarizes two sets of annotations. Panel~(a) groups 93 papers on world modeling by representation and role. Panel~(b) groups 131 papers on self-improvement by feedback source and update target. A study that updates both its world model and its policy contributes to both corresponding columns in panel~(b). Figure~\ref{fig:literature-dendrogram} groups all 193 cited works by similarities in the vocabulary of their titles and abstracts.

\begin{figure}[t]
\centering
\includegraphics[width=\columnwidth]{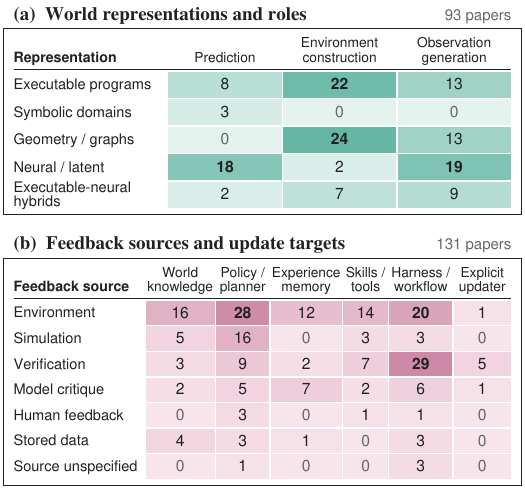}
\caption{World representations, feedback sources, and update targets. Each cell counts papers with both the row and column labels. A paper can appear in several cells. For papers with multiple applications, the two labels can come from different configurations. Explicit updaters are improvement procedures that are themselves learned or revised.}
\label{fig:corpus-mechanisms}
\end{figure}

\begin{figure*}[p]
\centering
\includegraphics[trim=27bp 10bp 39bp 5bp,clip,width=\textwidth,height=\dimexpr\textheight-4\baselineskip\relax,keepaspectratio]{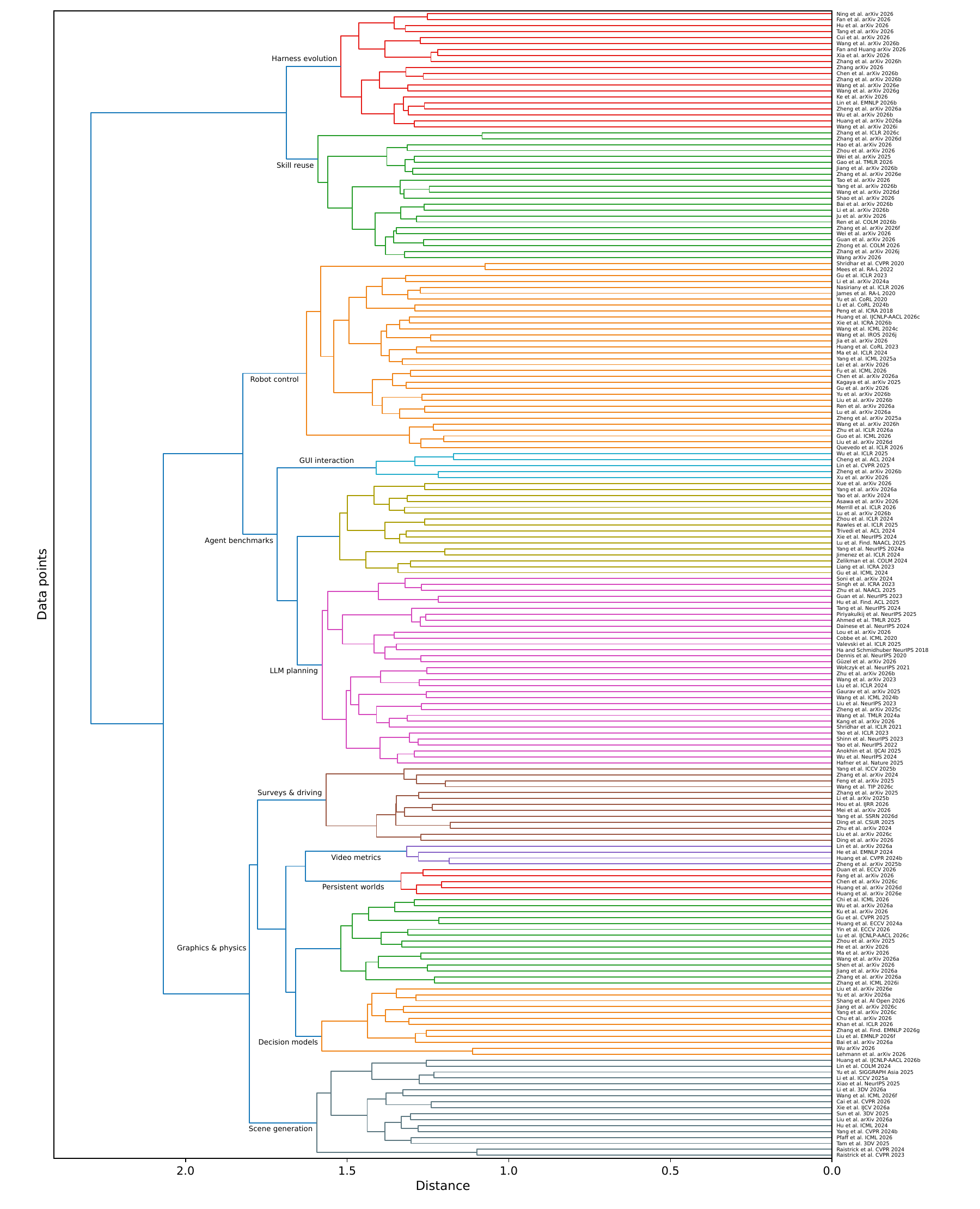}
\caption{Hierarchical clustering of 193 works cited in this survey. Each leaf represents one work. We apply Ward linkage to length-normalized TF--IDF vectors of words and word pairs from each title and abstract. The horizontal axis gives the distance at which branches merge. We label 12 clusters by their recurring topics.}
\label{fig:literature-dendrogram}
\end{figure*}

\section{Code-Driven World Modeling}
\label{sec:world-modeling}

Executable representations can predict external dynamics, define environments, or render observations. Several methods in Table~\ref{tab:world-representations} serve more than one of the roles shown in Figure~\ref{fig:world-roles}. A program might, for example, update object positions and pass them to a renderer.

\subsection{World Representations}
\label{sec:world-representations}

\begin{table*}[t]
\caption{Functions of executable world representations, grouped by primary role. A dash marks a role not explicitly described in the source material reviewed.}
\label{tab:world-representations}
\centering\small
\setlength{\tabcolsep}{2pt}
\setlength{\aboverulesep}{1pt}
\setlength{\belowrulesep}{1pt}
\renewcommand{\arraystretch}{1.0}
\begin{tabular*}{\textwidth}{@{\extracolsep{\fill}}L{0.29\textwidth}L{0.30\textwidth}ccc@{}}
\toprule
\textbf{Method} & \textbf{Representation} & \textbf{State prediction} & \textbf{Construction} & \textbf{Observation} \\
\midrule
\rowcolor[HTML]{EDF2F8}
\multicolumn{5}{c}{\bfseries\itshape State and belief prediction} \\
WorldCoder~\citep{tang2024worldcoder} & Python transition and reward rules & \covered & \unassigned & \unassigned \\
PSALM~\citep{zhu2025psalm} & Symbolic action semantics & \covered & \unassigned & \unassigned \\
PoE-World~\citep{arxiv250510819} & Weighted programmatic experts & \covered & \unassigned & \unassigned \\
OneLife~\citep{arxiv251012088} & Modular probabilistic laws & \covered & \unassigned & \unassigned \\
PatchWorld~\citep{arxiv260530880} & Belief-state program & \covered & \unassigned & \covered \\
\rowcolor[HTML]{EDF2F8}
\multicolumn{5}{c}{\bfseries\itshape Environment construction} \\
Code2Worlds-2~\citep{arxiv261017651} & Scene code with physical attributes & \unassigned & \covered & \unassigned \\
\rowcolor[HTML]{EDF2F8}
\multicolumn{5}{c}{\bfseries\itshape Observation generation} \\
Code2World~\citep{arxiv260209856} & HTML for the predicted next screen & \unassigned & \unassigned & \covered \\
Code World Model~\citep{chen2026codeworld} & World program and visual proxy & \unassigned & \covered & \covered \\
Programmable World Model~\citep{arxiv260910540} & World program and state-augmented oriented boxes & \unassigned & \covered & \covered \\
\bottomrule
\end{tabular*}
\end{table*}

A planner can query an executable world model to compare the consequences of candidate actions. WorldCoder represents transition and reward functions as Python programs constrained by observed interactions and the existence of a reward-reaching plan~\citep{tang2024worldcoder}. The planner can simulate an action before executing it. If the observed transition contradicts a rule, the agent can edit it and replay earlier transitions to test the repair.

These queries can be expressed in terms of three mechanisms:
\begin{align}
  \hat{s}_{t+1} &\sim T_{\phi}(\cdot\mid \hat{s}_t,a_t), \\
  \hat{o}_{t+1} &\sim O_{\psi}(\cdot\mid \hat{s}_{t+1},c_{t+1}), \\
  \hat{r}_{t+1} &= R_{\rho}(\hat{s}_t,a_t,\hat{s}_{t+1}).
\end{align}
Hats denote model predictions. The transition component $T_{\phi}$ predicts the next state after action $a_t$. The observation component $O_{\psi}$ generates an observation of that state under camera or sensor configuration $c_{t+1}$, and $R_{\rho}$ assigns a reward to the transition. The subscripts $\phi,\psi,\rho$ identify the editable components. A program can implement several mechanisms together or omit a reward model.

Symbolic action models expose parameters, preconditions, and effects to a planner. LLM-DM constructs PDDL domains and uses validator and human feedback to correct them~\citep{arxiv230514909}. PSALM takes predicates and action signatures as input and infers action semantics from interaction~\citep{zhu2025psalm}. In either case the plan is valid only under the supplied vocabulary and inferred action effects.

Programs can also combine several rules to model uncertainty in state transitions. PoE-World combines programmatic experts in an exponentially weighted product~\citep{arxiv250510819}. Each expert constrains part of the predictive distribution. Editing an expert changes its rule. Reweighting it changes the rule's influence. OneLife infers modular probabilistic laws from one episode of unguided exploration in Crafter-OO, where object state is supplied~\citep{arxiv251012088}. Laws apply when their preconditions hold. This separates uncertainty about the domain's rules from uncertainty about the current state.

PatchWorld learns a Python belief-state program from offline text observations and actions~\citep{arxiv260530880}. It parses observations, initializes a belief, predicts action effects, and corrects the belief with each observation. Some variables available in a fully observed model must be inferred or remembered here.

The ability to distinguish competing programs depends on which interactions an agent can observe or initiate. WorldCoder can test competing programs by acting in the environment~\citep{tang2024worldcoder}. GIF-MCTS tests programs against offline transitions~\citep{arxiv240515383}, and PatchWorld learns from partially observed trajectories~\citep{arxiv260530880}. Models that predict different outcomes for an untried action can agree on the entire offline record.

\begin{figure*}[t]
\centering
\includegraphics[width=\textwidth]{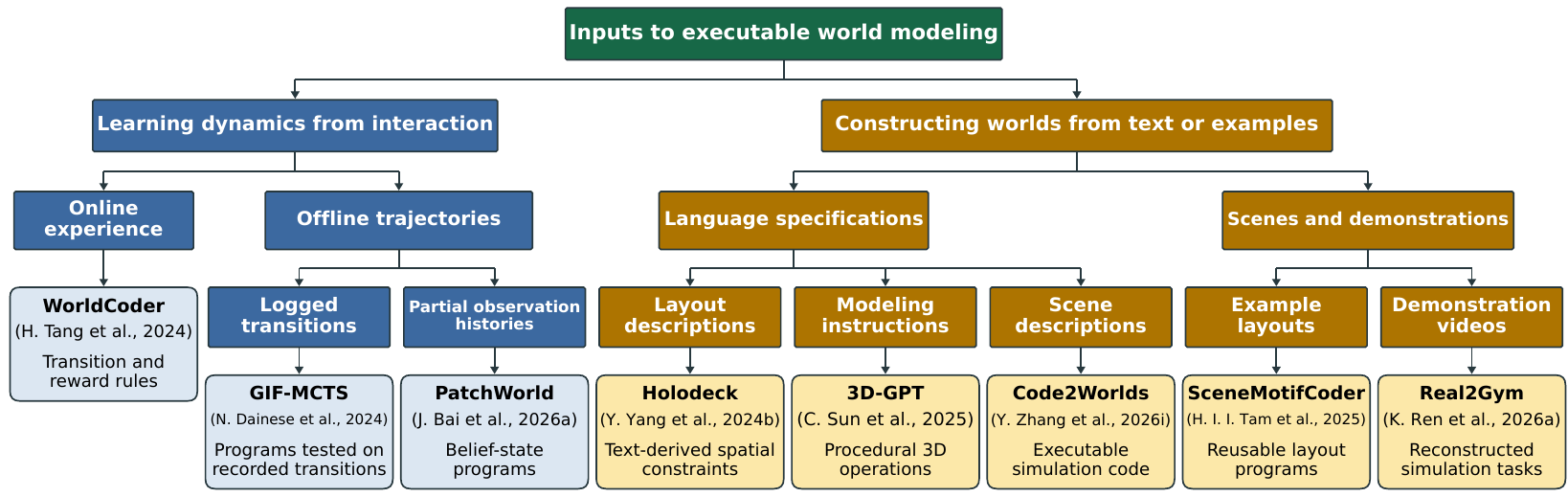}
\caption{Inputs to executable world modeling. Interaction traces supply examples of how an environment responds to actions. Language specifications, example layouts, and demonstration videos guide the construction of a world. Each leaf names a representative method and the representation or procedure it derives from its input.}
\label{fig:world-model-inputs}
\end{figure*}

Learned models can encode a world as spatial occupancy or as a sequence of tokens. UrbanDiffusion represents a scene as semantic occupancy, and OccSora models how occupancy evolves along a trajectory~\citep{arxiv240311697,arxiv240520337}. An occupancy error can be localized in space. In an action-conditioned video predictor such as iVideoGPT, actions, observations, and rewards share a token sequence~\citep{arxiv240515223}. Testing an action therefore requires comparing the predicted sequence with what follows that action in the environment.

An editable scene exposes object positions and depth even when a camera view hides them. SceneCraft retains the scene graph and Blender program behind a render, so an agent can inspect an occluded object before editing its layout~\citep{arxiv240301248}.

Code World Model passes a compiled proxy and structured text to a video generator~\citep{chen2026codeworld}. Programmable World Model instead projects state-augmented oriented boxes into the camera view~\citep{arxiv260910540}. Both give the program control of coarse spatial relations while the renderer supplies finer details. For articulated robots, GRADRobot conditions rendering on robot geometry and joint configuration~\citep{li2026gradrobot}. The observed shape can then be checked at a specified pose. A box supplies a cheaper description of placement but leaves the articulation underdetermined.

In graphical interfaces, an agent may need to predict the next screen or verify a sequence of actions. Code2World renders the predicted screen after a GUI action in HTML~\citep{arxiv260209856}. AppDeltaWorld grounds generated code in action transitions and retrieved application structure~\citep{arxiv260805891}. WebWorld uses structured intermediate states to link web evidence and scene observations to a multistep plan~\citep{huang2026webworld}. Next-screen prediction and plan verification require different state information.

\subsection{World Construction}
\label{sec:world-construction}

Interaction traces reveal dynamics, while specifications and examples guide world construction, as shown in Figure~\ref{fig:world-model-inputs}. An indoor scene can place a drawer correctly yet leave too little clearance to open it. SceneSmith constructs simulation-ready indoor scenes~\citep{arxiv260209153}. Code2Games also connects the scene to gameplay rules and tests their behavior in the engine~\citep{arxiv261005033}.

Code2Worlds translates scene descriptions into simulation code and refines generated worlds using rendered feedback~\citep{arxiv260211757}. CoDeR links world concepts, executable rules, and visual outputs~\citep{arxiv260926458}. Figure~\ref{fig:world-construction-methods} shows four related approaches: Code2Worlds builds dynamic scenes, Code2Worlds-2 adds simulator-based physical refinement, Code2Games connects the scene to gameplay, and Code2RSI combines repair of individual world programs with updates to reusable construction harnesses.

\begin{figure*}[t]
\centering
\includegraphics[width=\textwidth]{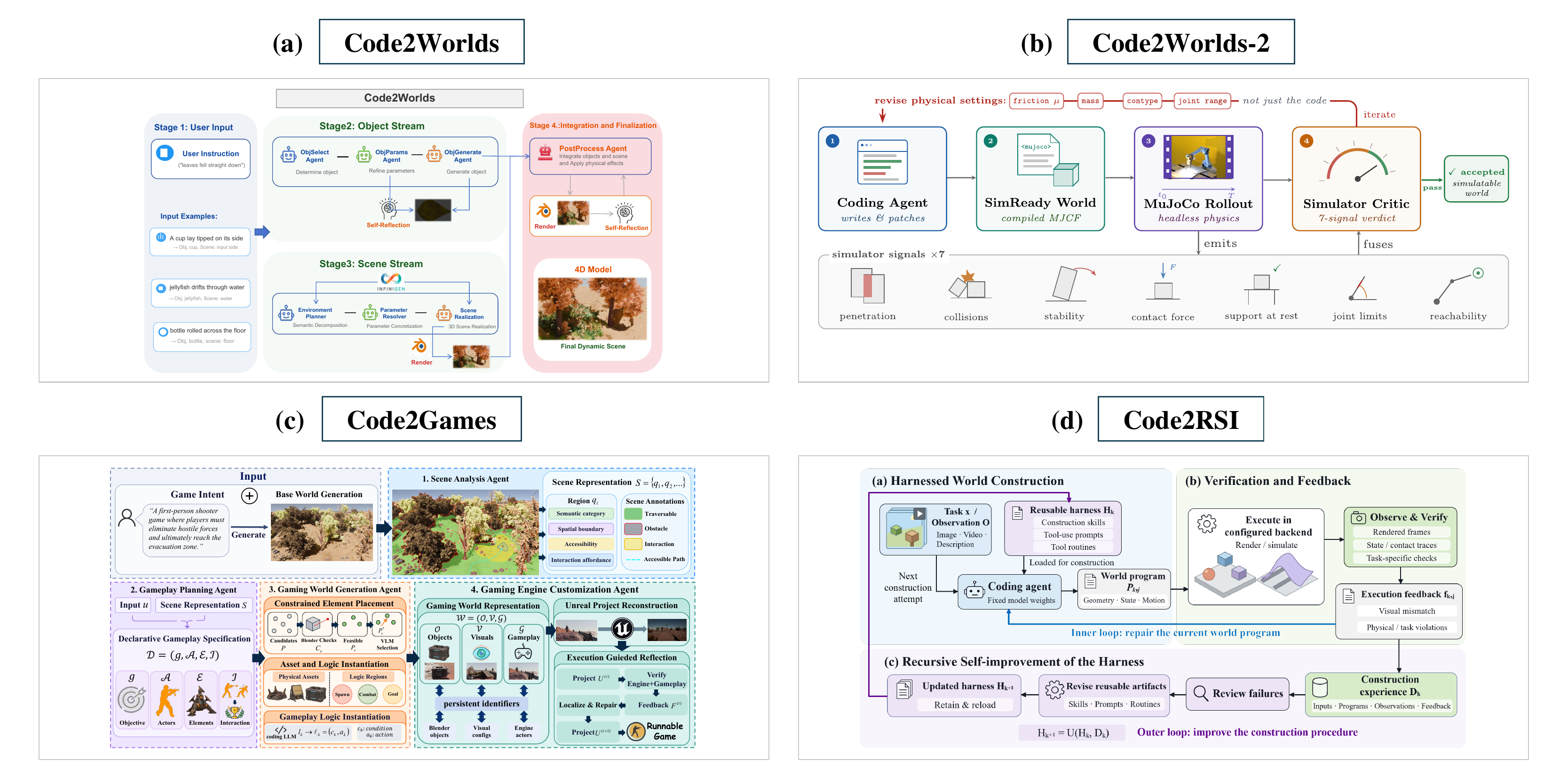}
\caption{Four agentic frameworks for executable world construction. (a) Code2Worlds generates dynamic 4D scenes from text through object and scene streams, followed by render-based self-reflection~\citep{arxiv260211757}. (b) Code2Worlds-2 compiles visual scenes into simulator-ready worlds and refines physical settings using simulator feedback~\citep{arxiv261017651}. (c) Code2Games plans gameplay and realizes a runnable game from game intent and a base world~\citep{arxiv261005033}. (d) Code2RSI repairs individual world programs using execution feedback and updates reusable construction harnesses across tasks~\citep{hu2026code2rsi}.}
\label{fig:world-construction-methods}
\end{figure*}

Procedural generators can reuse the same rules to build many different scenes. Infinigen generates natural-scene assets, geometry, and materials from randomized rules. Infinigen Indoors adds indoor objects and placement constraints~\citep{raistrick2023infinigen,raistrick2024indoors}. Varying generator parameters supplies scene diversity and ground truth without requiring an agent to revise the generator.

The source of a placement rule determines where to repair it. Holodeck derives spatial constraints from a description and retrieves the assets~\citep{arxiv231209067}. 3D-GPT translates instructions into procedural modeling operations, while SceneMotifCoder learns editable arrangement programs from examples~\citep{arxiv231012945,arxiv240802211}. Changing a reusable rule affects later layouts as well as the current scene.

A visually detailed mesh may still lack collision geometry, joint limits, or material properties needed for manipulation. Procedural assets expose some of these quantities as parameters. When an object moves unexpectedly, what the agent can inspect depends on which properties the asset provides and which the engine supplies.

Rendered views can help identify which step introduced an error into a scene. SceneCraft renders a scene graph translated into Blender code, while BlenderAlchemy searches over graphics edits using visual feedback~\citep{arxiv240301248,arxiv240417672}. Either approach can detect a misplaced object in a render. When two layouts look alike from one camera, another view or a query to the scene graph can resolve their relative depth. In a dynamic scene, the time a discrepancy first appears can help locate its cause. SimWorlds combines visual inspection with deterministic checks and runtime state queries~\citep{arxiv260701766}. A constraint violation present before rendering points to the corresponding construction stage.

A scene can also control a learned renderer. VideoDirectorGPT plans entity layouts, LiVER renders layout, lighting, and camera controls, and Programmable World Model projects state-augmented oriented boxes~\citep{arxiv230915091,arxiv260407966,arxiv260910540}. These controls specify observable properties against which to check an image. Testing the underlying interaction requires executing the scene.

Code2Worlds-2 compiles a scene into simulator-ready geometry and physical attributes, then refines it using simulator feedback~\citep{arxiv261017651}. The engine can test contact, joints, and motion.

RoboGen connects generated tasks and simulations to supervision for skill acquisition~\citep{arxiv231101455}. Here a downstream policy score reflects the tasks and supervision as well as the simulator. A physical test directed at a specific contact or joint can distinguish a construction failure from a policy that has yet to learn the skill.

\begin{figure*}[t]
\centering
\includegraphics[width=\textwidth]{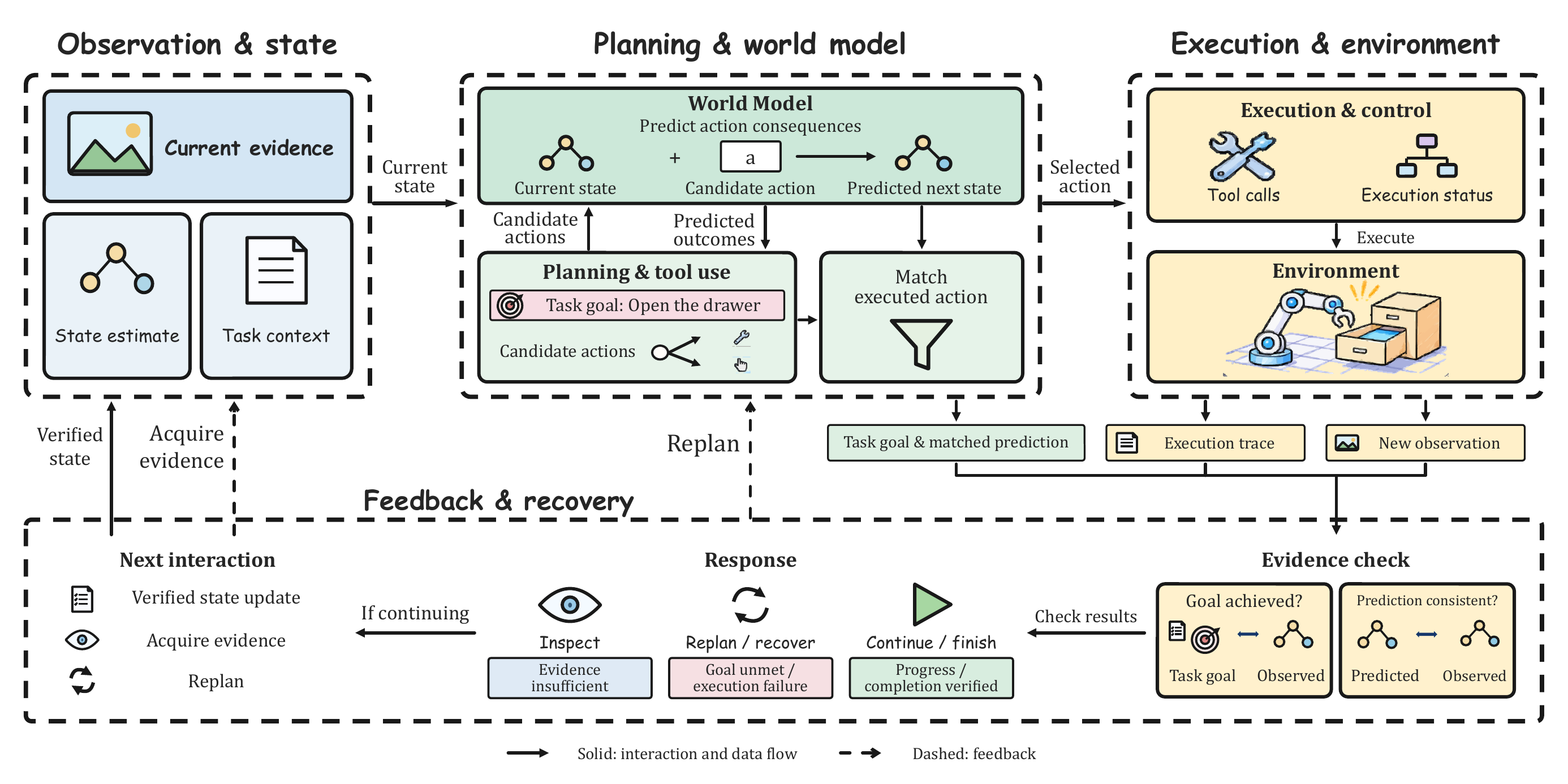}
\caption{Harness-mediated interaction and feedback. The planner queries the world model for candidate outcomes and matches a prediction to the action taken. Execution traces and new observations support separate checks of task progress and prediction consistency. These checks guide further inspection, replanning, recovery, or continuation. Solid arrows show interaction and data flow. Dashed arrows show feedback.}
\label{fig:harness-interaction}
\end{figure*}

\subsection{Execution and Prediction}
\label{sec:world-execution}

Some models predict the next frame directly, while others update an explicit world state before rendering it. GameNGen predicts action-conditioned game frames~\citep{arxiv240814837}. In Code World Model a program advances the state before rendering~\citep{chen2026codeworld}. DriveArena similarly passes a traffic simulator's updated layout to a visual generator~\citep{arxiv240800415}. In the latter two systems the state change can be inspected even when its consequence is hidden from the camera.

A planner can use executable dynamics to test competing predictions or to turn an abstract plan into concrete actions. A reward-reaching plan in WorldCoder can lead the agent to a state where programs consistent with earlier transitions predict different outcomes~\citep{tang2024worldcoder}. TheoryCoder uses Fast Downward to plan over a PDDL abstraction and breadth-first search in a synthesized Python transition model to realize the abstract steps~\citep{arxiv250320124}. The planner determines which transitions to query and at what level of detail.

In Code World Model and Programmable World Model, the program retains entity state across rendered views~\citep{chen2026codeworld,arxiv260910540}. A harness can query that state before and after an action and compare the recorded change with the corresponding views. A camera revisit tests whether state evolved while an object was out of view. LiveWorld models those unseen changes so that a returning camera can reveal a later stage of the event~\citep{duan2026liveworld}. Retrieving the object's earlier appearance alone would leave its intervening motion unresolved.

\subsection{Verification and Revision}
\label{sec:world-verification}

A specification provides the reference for a constructed world. A prediction about an external world requires an independently observed outcome.

VETR records supported writes and captured state, then tests a candidate graphics repair for both the requested edit and preservation of other captured properties~\citep{arxiv261013098}. The test establishes which state changed. A render supplies separate evidence about the visual goal.

In PatchWorld an execution mismatch supplies a counterexample for repairing a belief program~\citep{arxiv260530880}. In Code2Worlds-2 simulator feedback identifies problems with the generated physical world~\citep{arxiv261017651}. A useful failure record gives the affected state, action, or physical property. It lets the agent rerun the failing case and check whether an edit has disturbed a transition that previously worked.

To test a retained repair on later tasks, the harness must record the action taken and its outcome. Section~\ref{sec:harness} describes how it collects that evidence. Section~\ref{sec:self-improvement} examines how the harness and its revision procedure can themselves change across tasks.

\section{The Agent Harness for World-Model Interaction}
\label{sec:harness}

A harness can act on stale state or report success before an action is complete, even when the world model predicts its outcome correctly. The sequence in Figure~\ref{fig:harness-interaction} traces one action from prediction through execution and recovery.

\subsection{Observation and State Management}

What the harness observes affects both action selection and failure diagnosis. VIGA inspects additional views before editing a scene, retaining recent plans, edits, and renders in context~\citep{arxiv260111109}. ASPIRE records inputs, outputs, and observations at individual perception and control calls~\citep{arxiv260700272}. One can resolve a scene ambiguity before acting; the other can locate the call at which execution failed.

Tracking an action requires identifying its target and determining when the action takes effect. Code2Games maintains correspondence between visible entities, generated objects, and engine identifiers in a shared scene--gameplay representation~\citep{arxiv261005033}. This binds edits to their targets during world generation and engine adaptation. A gripper command can return before motion ends. RegenHarness commits a task-state change only after verification~\citep{arxiv260927612}.

\begin{figure*}[t]
\centering
\includegraphics[width=\textwidth]{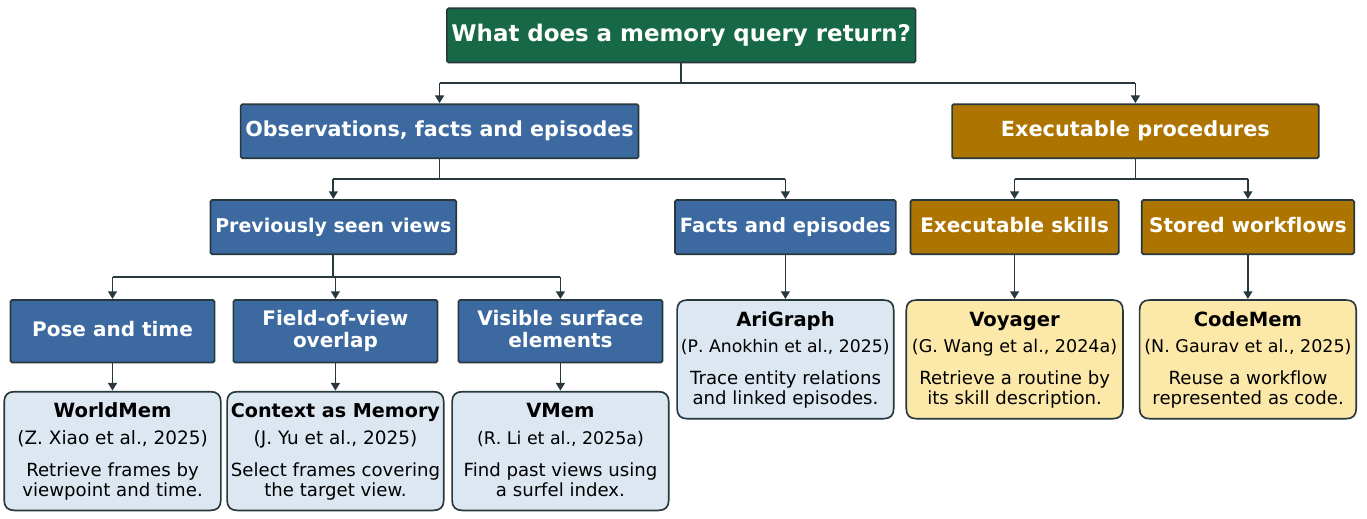}
\caption{Memory queries in world-model interaction. A view can be retrieved by camera pose and time, overlapping fields of view, or visible surface elements. Other queries recover facts and linked episodes or return an executable skill or workflow.}
\label{fig:memory-queries}
\end{figure*}

A memory query can retrieve a view, an event, or a procedure, as illustrated in Figure~\ref{fig:memory-queries}.
WorldMem indexes views by pose and time, Context-as-Memory selects frames by field-of-view overlap, and VMem retrieves observations through visible surface elements~\citep{arxiv250412369,arxiv250603141,arxiv250618903}. These queries recover what a handle looked like. A planner asking which action moved it can instead retrieve relations between entities and past events, as in AriGraph~\citep{arxiv240704363}.

Retrieval can leave conflicting evidence in context. MMA weights items by source reliability, age, and agreement with other memories~\citep{lu2026mma}. SHAPER instead changes how a context builder selects and formats trajectory history for a frozen planner~\citep{arxiv260811350}.

Voyager retrieves executable skills by description~\citep{wang2023voyager}. Uni-Skill requests implementations when existing skills are insufficient, and CodeMem represents reusable workflows in code~\citep{arxiv260302623,arxiv251215813}. View retrieval requires geometric correspondence, while skill reuse requires compatible actions. A position-controlled grasp routine, for example, needs an interface that accepts position commands.

\subsection{Planning and Tool Use}

A GUI action identifies both an operation and a location. SeeClick tests localization on screenshots, ShowUI conditions action selection on visual and action history, and OS-Atlas studies grounding across platforms~\citep{arxiv240110935,arxiv241117465,arxiv241023218}. A misplaced click can explain failure even when the intended operation was appropriate.

An agent can express a goal as spatial constraints for a planner or as a program that calls available tools. VoxPoser grounds an instruction's spatial constraints and affordances in three-dimensional value maps for trajectory planning~\citep{arxiv230705973}. ProgPrompt specifies available objects and actions in program-like plans~\citep{arxiv220911302}. Code as Policies generates functions that process perceptual outputs and call control APIs~\citep{liang2023policies}. CodeAct executes Python actions and returns outputs or errors as observations~\citep{arxiv240201030}.

A planner must express candidate actions in a form its predictor can evaluate. WorldCoder queries transition and reward functions~\citep{tang2024worldcoder}. TheoryCoder searches for executable steps that realize a symbolic plan~\citep{arxiv250320124}, so its abstraction must agree with the underlying dynamics.

One-step prediction can support action selection. Code2World predicts renderable next screens for GUI actions~\citep{arxiv260209856}. RSI-Anything distinguishes one-step outcome selection from multi-step planning, which requires an adapter to propagate planning state~\citep{arxiv261013912}.

Tycho studies when to build, test, repair, use, or bypass an executable hypothesis during interactive games~\citep{arxiv260728287}. Modeling and observation consume resources; their value depends on uncertainty and the cost of acting directly. Replanning after fresh observations can limit compounded rollout error. Comparisons should charge both model queries and environmental actions to the complete interaction policy.

\subsection{Execution and Control}

The harness coordinates short action sequences with observation, verification, and replanning. HarnessWAM's task manager tracks scene belief, dependencies, and execution state while a world-action model produces short action sequences~\citep{arxiv260809516}. Its graph can require observation and verification before a motor operation becomes available. GaP also represents perception and control as executable graph nodes and rehearses alternative graphs in simulation~\citep{arxiv260705369}.

HarnessWAM's task manager maps operations to typed primitives. Progress events determine when to issue the next command, collect another observation, or replan.

AutoHarness uses environmental feedback to synthesize action constraints or compile a complete game policy~\citep{arxiv260303329}. A runtime using constraints needs a separate action proposer. A compiled policy must select an action in every state it encounters.

Runtime configuration determines how a proposed edit executes. Code2Games combines compilation diagnostics, runtime feedback, and gameplay tests during engine adaptation~\citep{arxiv261005033}. Source validity, successful loading, and correct interaction require distinct checks.

An interpreter's output can serve directly as an observation in CodeAct~\citep{arxiv240201030}. For a robot, evidence of command dispatch and evidence of physical effect can arrive separately~\citep{arxiv260927612}.

Hybrid worlds can expose inconsistent state and imagery. Code World Model and Programmable World Model condition observations on structured worlds~\citep{chen2026codeworld,arxiv260910540}. The harness must associate each observation with its action and state step so that rendering lag is not misdiagnosed as faulty dynamics.

Under a fixed budget, the harness must decide what evidence to keep and when to retry or stop. A shortened trace must retain the evidence used by the next operation. After a failed grasp, the contact result and object identity may be enough to choose a retry. A physical retry can require a verified reset. RADAR orders reset operations around their dependencies~\citep{arxiv260311811}, so the recovery procedure affects both the cost of another attempt and the state in which it begins. Termination and retry budgets are part of an interaction policy. RegenHarness bounds recovery and governs mission versions~\citep{arxiv260927612}. Evaluation should charge model construction and validation alongside inference, execution, and retries.

\subsection{Feedback and Recovery}

Compilation checks for source-level errors, runtime tests verify successful execution, transition tests assess behavior, and render comparisons check visible outcomes. In BlenderGym and WorldSolver, an edit can improve an image while leaving a physical constraint violated~\citep{arxiv250401786,arxiv261008720}.

DramaAgent uses persistent character and story state to localize errors across generated scenes and direct a repair to the affected segment~\citep{huang2026dramaagent}. The retained state supports continuity within a production.

Recovery can change the next action, the knowledge the agent retains, or the procedures it reuses. ViReSkill replans from the current visual state and stores successful plans~\citep{arxiv250924219}. The retry tests recovery. Later tasks test the retained plan.

For example, WorldCoder uses experience to revise a transition program, while Voyager retains executable behaviors~\citep{tang2024worldcoder,wang2023voyager}. The failing case tests the repair. Earlier successes test what the edit preserves. Section~\ref{sec:self-improvement} follows those changes across episodes.

\section{Self-Improvement and Co-Evolution}
\label{sec:self-improvement}

Opening a locked door changes the task state. Learning that it requires a key changes world knowledge. Retaining a prerequisite check changes the harness. Either revision can outlast the episode even if the procedure that proposes edits stays fixed.

\subsection{World-Model Improvement}
\label{sec:world-improvement}

The structure of a world model influences how precisely an agent can trace a prediction error to its source. Code-as-World executes and renders physical hypotheses expressed as programs, allowing a mismatch to be traced to a particular operation~\citep{arxiv260827549}. Later tasks may inherit the corrected program, an error record, or training data from the execution.

A prediction error can reveal a faulty precondition, effect, numerical rule, or object attribute. WorldCoder searches for a repair consistent with both observed transitions and a reward-reaching plan~\citep{tang2024worldcoder}. Representations determine the unit of revision. PoE-World composes programmatic experts within a probabilistic predictor~\citep{arxiv250510819}; OneLife separates reusable domain laws from current environment state~\citep{arxiv251012088}. Compared with rewriting a monolithic transition function, these designs localize disagreement to an expert or rule.

An agent can store a correction alongside the failed action, retrieve it on a later attempt, or incorporate it into the predictor. This choice affects reuse and whether a prediction can be traced to the original observation. PatchWorld repeatedly searches for belief-program revisions using counterexamples from execution on fixed offline data~\citep{arxiv260530880}. Online improvement can also change which experience the agent collects. WorldEvolver stores observed transitions in episodic memory and derives rules from prediction errors in semantic memory while keeping world-model and agent weights frozen~\citep{zhang2026worldevolver}. It filters predictions by confidence before passing them to the agent.

VideoAgent refines a video plan for the current episode and collects experience for later generation~\citep{arxiv241010076}. World-R1 uses feedback from pretrained geometry and vision-language models to update a video generator through reinforcement learning~\citep{wang2026worldr1}. The first edit can change which action is taken now. Updating a generator changes how it responds to future inputs.

As the policy changes, the trajectories it visits can expose new prediction errors. PROWL seeks high-error trajectories near the behavior distribution. ConfAL-WM uses confidence estimates to select data and localize predictor updates~\citep{arxiv260518803,arxiv260825572}. The acquisition signal thus distinguishes a prediction already contradicted by experience from a region where further evidence may be useful.

Stronger agents can visit longer or unfamiliar trajectories, changing the predictor's operating distribution. RSI-Anything couples prediction-guided action and feedback selection with reliability-triggered predictor adaptation and compatibility checks~\citep{arxiv261013912}. The agent and its predictor can change on different rounds.

\subsection{World-Model-Guided Policy and Planner Improvement}
\label{sec:world-guided-improvement}

A policy or planner trained on predictions can retain a change even when the predictor stays fixed. DreamPlan trains a planner in a learned video model, while WMPO uses pixel-space rollouts to improve a vision-language-action policy~\citep{arxiv260316860,arxiv251109515}. As the learner tries new actions, its rollouts can reach states the predictor models poorly. RAW-Dream filters unreliable imagined trajectories before policy learning~\citep{arxiv260512334}. Independent execution tests whether the resulting behavior transfers.

Predictions can also guide the choice of training examples. RoboCoach uses imagined failures to select skills for expert demonstrations~\citep{arxiv260939685}. The predictor selects the case, and the expert supplies the corrective behavior. In imagined rollouts the predictor supplies the consequences as well.

Reward design changes another source of supervision. Eureka evolves executable rewards used to train robot policies through reinforcement learning~\citep{arxiv231012931}. Code improves the learner's supervision here; the reward-generation loop, policy learning, and environment dynamics remain separate mechanisms.

\subsection{Harness Improvement}
\label{sec:harness-improvement}

A harness can preserve feedback as advice for the agent or as a check that runs automatically. Reflexion stores verbal feedback for later attempts with fixed model weights~\citep{arxiv230311366}. A stored warning leaves the agent to recognize a missing precondition. An executable check can test it on each call.

Self-Harness uses its fixed model and current harness to propose bounded edits for recurring weaknesses and tests them for regressions~\citep{selfharness2026}. Cases reused for validation become part of development.

EmbodiSkill distinguishes a faulty skill from an executor's failure to follow it~\citep{arxiv260510332}. PRACTICE revises and consolidates skills for frozen executors, while CODESKILL trains the maintenance policy on skill quality and downstream execution rewards~\citep{arxiv260830760,arxiv260525430}.

SkillWeaver turns practiced web interactions into callable APIs, and FlowEvo tracks later use of skills derived from successful workflows~\citep{arxiv250407079,arxiv260721596}. SkillSmith manages dependencies between skills and their tools~\citep{arxiv260601314}.

\begin{figure*}[t]
\centering
\includegraphics[width=\textwidth]{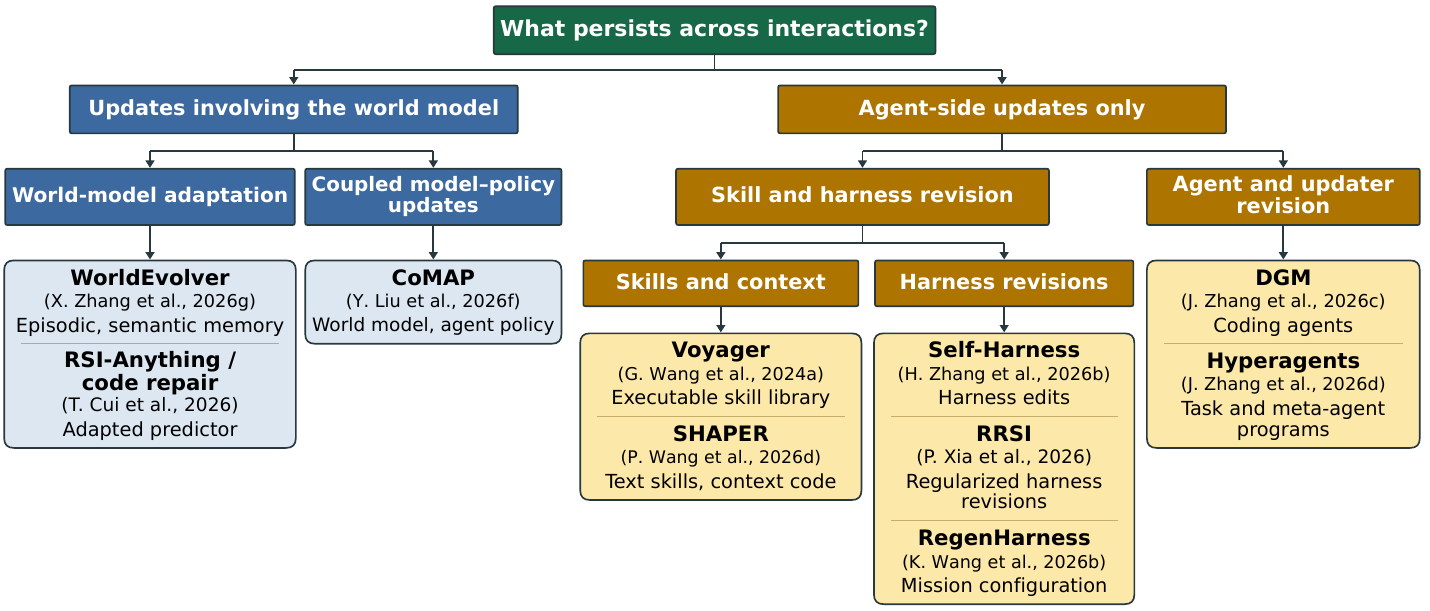}
\caption{Persistent updates across interactions. The blue branch groups updates involving the world model, including joint updates to the model and policy. The gold branch groups agent-side updates to skills, harnesses, agents, and update procedures. Each entry identifies the method and the artifact it retains for later interactions.}
\label{fig:persistent-updates}
\end{figure*}

A harness update can change both the instructions agents follow and the information they receive. Meta-Team uses post-task communication and retained execution context to revise behavior and team organization~\citep{arxiv260529790}. A new handoff can determine whether the agent checking an outcome receives the relevant observation. SHAPER jointly optimizes textual skills and a Python context builder around a frozen planner and executor~\citep{arxiv260811350}. The skills guide action, and the builder selects and formats trajectory history. The action interface and parser stay fixed.

These artifacts have different transfer requirements. A callable skill needs compatible actions, textual guidance needs an executor that can interpret it, and a context builder may rely on privileged simulator state.

Acceptance determines which proposed rules later tasks inherit. HarnessFix traces a failure to the implementation responsible before proposing a scoped repair~\citep{arxiv260606324}. VASO tests skill contracts and induced plans against temporal specifications in a predefined transition system~\citep{arxiv260605395}. The trace identifies where to edit. The contract identifies which effects of that edit have been checked.

An expressive harness search can fit its feedback rather than improve reusable capability. RRSI addresses this problem on both sides of the update: proposal constraints limit and direct changes, while selection screens for leakage, uncertain gains, and unjustified complexity~\citep{arxiv260924972}. Its structural pruning removes components that no longer justify their presence. Harness evolution thus selects executable behaviors using finite, adaptively reused evidence.

Embodied deployment adds a release boundary. RegenHarness separates proposed changes from versions authorized for later missions, preserving regression checks and rollback information~\citep{arxiv260927612}. Its updater cannot weaken the acceptance predicate or the execution commit gate. The physical trials demonstrate the execution workflow. The protocol specifies how to release a revision for a later mission. Its long-term benefit remains untested in those trials.

AgentDevel tracks fixes and regressions across successive releases~\citep{arxiv260104620}. DarwinX retains alternative harness lineages under a non-regression criterion~\citep{arxiv260807545}. A gain on one task family may justify keeping a branch without warranting a change to the deployed version.

The evidence used for selection also depends on the deployment setting. SCOPE adjusts external controls around a frozen video world model using development evidence and evaluates the resulting policy on held-out cases~\citep{arxiv260815043}. The held-out gain measures the effect of changing the controls around the predictor.

Harness-R1 scores an engineer's patches by rerunning a frozen target agent~\citep{arxiv260802276}. The engineer receives the learning signal, while the target agent's behavior measures the patch's effect. \citet{arxiv260530621} vary the evolver and task-solving model independently. Running an edit with a new consumer tests transfer. The quality and cost of subsequent edits test the updater.

\subsection{Recursive Self-Improvement}
\label{sec:rsi}

An agent that edits its own skills or harness participates in its own revision. In the narrower sense of RSI, it can change the procedure that produces those edits, one of the update targets in Figure~\ref{fig:persistent-updates}.

Let $H_k$ denote the retained harness and $U_k$ the procedure that proposes its next revision from experience $D_k$. A persistent update can be written schematically as
\begin{equation}
  H_{k+1}=\operatorname{Accept}\bigl(H_k,U_k(H_k,D_k)\bigr).
  \label{eq:harness-update}
\end{equation}
Acceptance may retain the incumbent harness. Even with fixed $U$, the agent can influence later proposals through its traces or edits proposed under $H_k$. Some studies call this feedback-dependent process recursive improvement. An editable $U_{k+1}$ can also change how proposals are made. Foundation-model weights can remain fixed in either case.

Self-modifying coding agents differ in which parts of the revision process they can edit. STOP applies a program improver to its own implementation while keeping the language model fixed~\citep{arxiv231002304}. SePO exposes the optimizer's own instructions to the same search that revises task prompts~\citep{arxiv260604465}. In both, an accepted edit can change how later edits are proposed. The outer acceptance criterion still bounds that search.

The Darwin G\"odel Machine (DGM) uses a frozen foundation model in a coding agent that edits its own implementation~\citep{zhang2025dgm}. Empirical evaluation and an archive preserve useful variants as stepping stones. Archive maintenance and parent selection remain fixed, bounding the scope of self-modification.

Hyperagents places the task agent and meta agent in one editable program~\citep{arxiv260319461}. Revisions can change task-solving logic and the generation of subsequent agents. The main experiments retain handcrafted parent selection, separating the editable updater from the outer search process.

An agent can improve at a task without becoming better at revising itself. Self-Harness and RRSI use the current agent's feedback to revise its harness~\citep{selfharness2026,arxiv260924972}. Hyperagents also exposes the revision procedure itself. A higher task score tests the revised agent. Evidence that the updater improved comes from the quality and cost of revisions it produces in later generations. This comparison requires the lineage of accepted versions, independent later tasks, and the resources spent proposing and testing candidates.

\subsection{Agent Harness and World Model Co-Evolution}
\label{sec:coevolution}

\begin{figure*}[t]
\centering
\includegraphics[width=\textwidth]{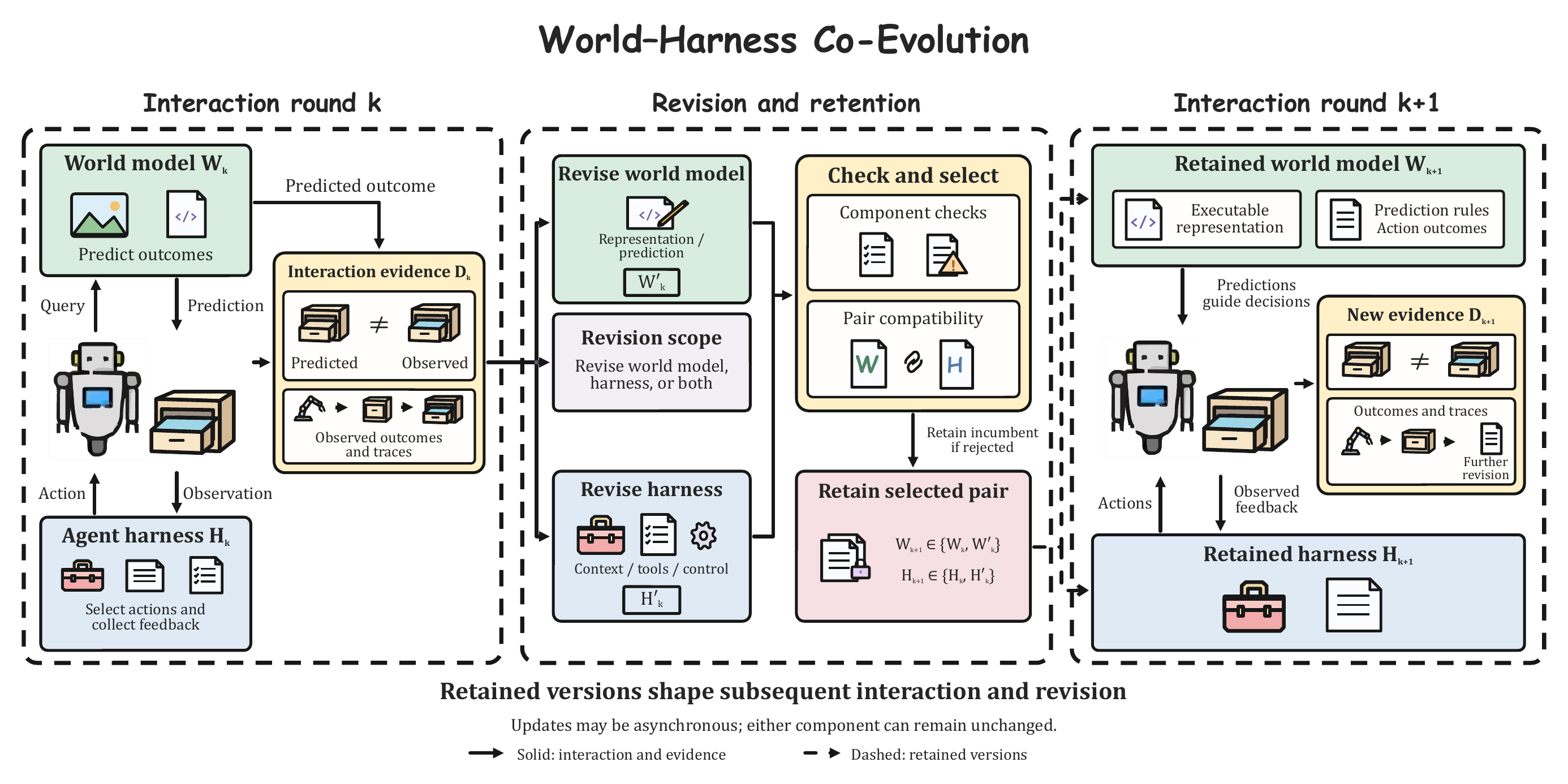}
\caption{Co-evolution of the agent harness and the world model. In round $k$, predictions, observed outcomes, and execution traces inform candidate revisions to either or both components. Component checks and pair compatibility guide selection. The retained pair shapes decisions and evidence collection in round $k+1$. Updates may occur asynchronously, and either component may retain its incumbent version.}
\label{fig:world-harness-coevolution}
\end{figure*}

In the framework shown in Figure~\ref{fig:world-harness-coevolution}, we trace how a model revision changes later actions and how a harness revision changes the evidence collected. RSI-Anything checks individual components and their compatibility before retaining a policy--model pair~\citep{arxiv261013912}. We apply this principle to a harness and a world model. For each executed action $a$ in round $k$, let $\tau_a$ be the trace segment recording its outcome and $\hat y_a$ the corresponding prediction. The set $\mathcal{E}_k$ contains these trace--prediction pairs.
\begin{equation}
  \begin{aligned}
    D_k &= \bigl\{\operatorname{align}(\tau_a,\hat y_a) : (\tau_a,\hat y_a)\in\mathcal{E}_k\bigr\},\\
    (W_{k+1}, H_{k+1}) &= \operatorname{update}(W_k, H_k, D_k; g, C).
  \end{aligned}
  \label{eq:coevolution}
\end{equation}
The update uses the goal $g$ for diagnosis and the prior cases $C$ for replay. Diagnosis selects a set of components $S\subseteq\{W_k,H_k\}$. When a verified action produces an effect that contradicts a model rule, $W_k$ enters $S$. A fault in execution or verification places $H_k$ in $S$. A trace can support both revisions.

When the diagnosis is unresolved ($\bot$), the harness can collect another observation within the available budget. If the cause remains unclear or $S=\varnothing$, the pair carries forward. Otherwise, the update procedures $U_k^W$ and $U_k^H$ propose edits to the selected components, extending the harness update in Equation~\ref{eq:harness-update} to either side. The resulting pair is retained if its interfaces match and replay succeeds on $D_k$ and the prior cases $C$.

The policy chooses among actions exposed by the harness. A change in the actions a policy prefers and a change in how the harness records their outcomes can produce different evidence for the next model revision.

WorldEvolver retains corrections in predictive memory while the model and agent weights stay fixed. Resetting memory between tasks tests how much later predictions and actions benefit from earlier corrections~\citep{zhang2026worldevolver}. CoMAP instead updates both the textual world model and the policy and evaluates task performance on unseen splits of ALFWorld and ScienceWorld~\citep{liu2026comap}. The learned agent-side component in that comparison is the policy.

In embodied learning, VLAW uses real rollouts to train a visual predictor whose imagined outcomes guide policy training~\citep{arxiv260212063}. World-VLA-Loop also uses rollouts from the improved policy to train the world model~\citep{arxiv260206508}. This closes a return path through the actions the policy takes. A return path through the harness would require a retained change in how evidence is acquired, such as a contact check that supplies new observations for learning the drawer's motion.

Experience can carry over through reusable procedures, executable models of the dynamics, or changes to the task curriculum. Executable worlds make failures repeatable. Real2Gym retains code-based procedures around fixed model weights, while F4R reconstructs robot failures for policy training before redeployment~\citep{arxiv260937089,arxiv260935575}. WorldCoder and TheoryCoder retain executable dynamics that their planners can query~\citep{tang2024worldcoder,arxiv250320124}. A curriculum changes yet another object. PAIRED generates environments using the performance gap between two agents~\citep{arxiv201202096}. In SimWorld Studio's navigation experiment, path length and obstacle density increase with success, while the agent accumulates rules derived from failures~\citep{arxiv260509423}.

Testing whether a revised harness improves the world model requires isolating the effect of the evidence it collects. On CodeContests, RSI-Anything holds the coder fixed to test whether adapting the predictor improves repair selection. In its GUI experiment, both policy and world model are updated. On the MiniWoB++ checkbox task, the authors track successful submissions and repeated clicks across versions~\citep{arxiv261013912}. These outcomes measure the behavior of the updated pair. Isolating a change in how it collects evidence would require varying the observation procedure with the policy held fixed.

HELIX tests revised harnesses and exports verified training records for a proposed model update~\citep{fan2026helix}. Its reported evaluation ends at that handoff. Across these configurations, the remaining question is whether observations collected by a revised harness improve the next world model enough to change decisions on an independent later task. Section~\ref{sec:evaluation} gives the component comparisons, and Section~\ref{sec:limitations} illustrates how to test the contribution of the new observations.

\section{Evaluation and Generalization}
\label{sec:evaluation}

\subsection{Tasks and Benchmarks}

The 62 resources in Table~\ref{tab:benchmark-coverage} cover seven dimensions, including physical fidelity and task success. The choice of measures depends on the components, observations, tasks, and budget in the comparison shown in Figure~\ref{fig:evaluation-controls}.

\begin{table*}[p]
\caption{Evaluation dimensions reported across 62 benchmarks, suites, and studies. Retention covers reuse across episodes or tasks. Resources include compute and interaction costs. A dash marks a dimension not explicitly reported in the source material reviewed.}
\label{tab:benchmark-coverage}
\centering\small
\newcommand{\coverageAuthor}[1]{\textcolor[HTML]{126398}{(\citeauthor{#1})}}
\setlength{\tabcolsep}{2pt}
\setlength{\aboverulesep}{1pt}
\setlength{\belowrulesep}{1pt}
\renewcommand{\arraystretch}{0.84}
\begin{tabular*}{\textwidth}{@{\extracolsep{\fill}}l*{8}{c}@{}}
\toprule
& & \multicolumn{2}{c}{\textbf{World properties}} & \multicolumn{4}{c}{\textbf{Evaluation outcomes}} & \\
\cmidrule(lr){3-4}\cmidrule(lr){5-8}
\raisebox{0.7ex}{\textbf{Benchmark / study}} & \raisebox{0.7ex}{\textbf{Year}} & \textbf{Visual} & \textbf{Physics} & \textbf{Execution} & \textbf{Task} & \textbf{Generalization} & \textbf{Retention} & \raisebox{0.7ex}{\textbf{Resources}} \\
\midrule
\rowcolor[HTML]{EDF2F8}
\multicolumn{9}{c}{\bfseries\itshape World and visual evaluation} \\
BlenderGym \coverageAuthor{arxiv250401786} & \tableciteyear{arxiv250401786} & \covered & \unassigned & \unassigned & \unassigned & \unassigned & \unassigned & \covered \\
4DCodeBench \coverageAuthor{arxiv261003715} & \tableciteyear{arxiv261003715} & \covered & \covered & \unassigned & \unassigned & \unassigned & \unassigned & \covered \\
Text2World \coverageAuthor{arxiv250213092} & \tableciteyear{arxiv250213092} & \unassigned & \unassigned & \covered & \unassigned & \unassigned & \unassigned & \unassigned \\
WorldSolver \coverageAuthor{arxiv261008720} & \tableciteyear{arxiv261008720} & \covered & \covered & \covered & \unassigned & \unassigned & \unassigned & \covered \\
Video2World \coverageAuthor{arxiv261004432} & \tableciteyear{arxiv261004432} & \covered & \covered & \covered & \unassigned & \unassigned & \unassigned & \covered \\
WorldCoder-Bench \coverageAuthor{arxiv260601869} & \tableciteyear{arxiv260601869} & \unassigned & \covered & \covered & \unassigned & \covered & \unassigned & \covered \\
PROWBench \coverageAuthor{arxiv261002205} & \tableciteyear{arxiv261002205} & \covered & \unassigned & \covered & \unassigned & \unassigned & \unassigned & \unassigned \\
World Editing \coverageAuthor{arxiv261002331} & \tableciteyear{arxiv261002331} & \unassigned & \unassigned & \covered & \unassigned & \unassigned & \unassigned & \covered \\
VBench \coverageAuthor{arxiv231117982} & \tableciteyear{arxiv231117982} & \covered & \unassigned & \unassigned & \unassigned & \unassigned & \unassigned & \unassigned \\
VBench-2.0 \coverageAuthor{arxiv250321755} & \tableciteyear{arxiv250321755} & \covered & \covered & \unassigned & \unassigned & \unassigned & \unassigned & \unassigned \\
VideoScore \coverageAuthor{arxiv240615252} & \tableciteyear{arxiv240615252} & \covered & \unassigned & \unassigned & \unassigned & \unassigned & \unassigned & \unassigned \\
PlayWorld \coverageAuthor{arxiv260813552} & \tableciteyear{arxiv260813552} & \covered & \covered & \unassigned & \covered & \unassigned & \unassigned & \unassigned \\
PhyGround \coverageAuthor{arxiv260510806} & \tableciteyear{arxiv260510806} & \unassigned & \covered & \unassigned & \unassigned & \unassigned & \unassigned & \covered \\
WorldArena \coverageAuthor{arxiv260208971} & \tableciteyear{arxiv260208971} & \covered & \covered & \unassigned & \covered & \unassigned & \unassigned & \unassigned \\
WorldGym \coverageAuthor{arxiv250600613} & \tableciteyear{arxiv250600613} & \unassigned & \unassigned & \unassigned & \covered & \unassigned & \unassigned & \covered \\
\rowcolor[HTML]{EDF2F8}
\multicolumn{9}{c}{\bfseries\itshape Embodied tasks} \\
RLBench \coverageAuthor{arxiv190912271} & \tableciteyear{arxiv190912271} & \unassigned & \unassigned & \unassigned & \covered & \unassigned & \unassigned & \unassigned \\
Meta-World \coverageAuthor{arxiv191010897} & \tableciteyear{arxiv191010897} & \unassigned & \unassigned & \unassigned & \covered & \covered & \unassigned & \unassigned \\
ManiSkill2 \coverageAuthor{arxiv230204659} & \tableciteyear{arxiv230204659} & \unassigned & \unassigned & \unassigned & \covered & \covered & \unassigned & \unassigned \\
ALFRED \coverageAuthor{arxiv191201734} & \tableciteyear{arxiv191201734} & \unassigned & \unassigned & \unassigned & \covered & \covered & \unassigned & \unassigned \\
ALFWorld \coverageAuthor{arxiv201003768} & \tableciteyear{arxiv201003768} & \unassigned & \unassigned & \unassigned & \covered & \covered & \unassigned & \unassigned \\
CALVIN \coverageAuthor{arxiv211203227} & \tableciteyear{arxiv211203227} & \unassigned & \unassigned & \unassigned & \covered & \covered & \unassigned & \unassigned \\
EmbodiedBench \coverageAuthor{arxiv250209560} & \tableciteyear{arxiv250209560} & \unassigned & \unassigned & \unassigned & \covered & \unassigned & \unassigned & \unassigned \\
CaP-X \coverageAuthor{arxiv260322435} & \tableciteyear{arxiv260322435} & \unassigned & \unassigned & \unassigned & \covered & \unassigned & \unassigned & \covered \\
SIMPLER \coverageAuthor{arxiv240505941} & \tableciteyear{arxiv240505941} & \unassigned & \unassigned & \unassigned & \covered & \covered & \unassigned & \unassigned \\
BEHAVIOR-1K \coverageAuthor{arxiv240309227} & \tableciteyear{arxiv240309227} & \unassigned & \unassigned & \unassigned & \covered & \unassigned & \unassigned & \unassigned \\
RoboCasa365 \coverageAuthor{arxiv260304356} & \tableciteyear{arxiv260304356} & \unassigned & \unassigned & \unassigned & \covered & \covered & \unassigned & \unassigned \\
LIBERO \coverageAuthor{arxiv230603310} & \tableciteyear{arxiv230603310} & \unassigned & \unassigned & \unassigned & \covered & \covered & \covered & \unassigned \\
LIBERO-PRO \coverageAuthor{arxiv251003827} & \tableciteyear{arxiv251003827} & \unassigned & \unassigned & \unassigned & \covered & \covered & \unassigned & \unassigned \\
\rowcolor[HTML]{EDF2F8}
\multicolumn{9}{c}{\bfseries\itshape Digital and tool-use tasks} \\
WebShop \coverageAuthor{arxiv220701206} & \tableciteyear{arxiv220701206} & \unassigned & \unassigned & \unassigned & \covered & \unassigned & \unassigned & \covered \\
OSWorld \coverageAuthor{arxiv240407972} & \tableciteyear{arxiv240407972} & \unassigned & \unassigned & \covered & \covered & \unassigned & \unassigned & \unassigned \\
AndroidWorld \coverageAuthor{arxiv240514573} & \tableciteyear{arxiv240514573} & \unassigned & \unassigned & \covered & \covered & \unassigned & \unassigned & \unassigned \\
AppWorld \coverageAuthor{arxiv240718901} & \tableciteyear{arxiv240718901} & \unassigned & \unassigned & \covered & \covered & \unassigned & \unassigned & \covered \\
ToolSandbox \coverageAuthor{arxiv240804682} & \tableciteyear{arxiv240804682} & \unassigned & \unassigned & \covered & \covered & \unassigned & \unassigned & \covered \\
AgentBench \coverageAuthor{arxiv230803688} & \tableciteyear{arxiv230803688} & \unassigned & \unassigned & \unassigned & \covered & \unassigned & \unassigned & \covered \\
Terminal-Bench 2 \coverageAuthor{arxiv260111868} & \tableciteyear{arxiv260111868} & \unassigned & \unassigned & \covered & \covered & \unassigned & \unassigned & \covered \\
CRUXEval \coverageAuthor{arxiv240103065} & \tableciteyear{arxiv240103065} & \unassigned & \unassigned & \covered & \unassigned & \unassigned & \unassigned & \unassigned \\
Tau-bench \coverageAuthor{arxiv240612045} & \tableciteyear{arxiv240612045} & \unassigned & \unassigned & \covered & \covered & \unassigned & \unassigned & \covered \\
Procgen \coverageAuthor{arxiv191201588} & \tableciteyear{arxiv191201588} & \unassigned & \unassigned & \unassigned & \covered & \covered & \unassigned & \covered \\
GameCode4D \coverageAuthor{arxiv261005033} & \tableciteyear{arxiv261005033} & \covered & \unassigned & \covered & \unassigned & \unassigned & \unassigned & \unassigned \\
GameDevBench \coverageAuthor{arxiv260211103} & \tableciteyear{arxiv260211103} & \covered & \unassigned & \covered & \covered & \unassigned & \unassigned & \covered \\
WebArena \coverageAuthor{zhou2024webarena} & \tableciteyear{zhou2024webarena} & \unassigned & \unassigned & \unassigned & \covered & \unassigned & \unassigned & \unassigned \\
SWE-bench \coverageAuthor{jimenez2024swebench} & \tableciteyear{jimenez2024swebench} & \unassigned & \unassigned & \covered & \covered & \unassigned & \unassigned & \unassigned \\
\rowcolor[HTML]{EDF2F8}
\multicolumn{9}{c}{\bfseries\itshape Continual learning and harness evaluation} \\
Continual World \coverageAuthor{arxiv210510919} & \tableciteyear{arxiv210510919} & \unassigned & \unassigned & \unassigned & \covered & \covered & \covered & \unassigned \\
TRACE \coverageAuthor{arxiv231006762} & \tableciteyear{arxiv231006762} & \unassigned & \unassigned & \unassigned & \unassigned & \unassigned & \covered & \unassigned \\
LifelongAgentBench \coverageAuthor{arxiv250511942} & \tableciteyear{arxiv250511942} & \unassigned & \unassigned & \unassigned & \covered & \unassigned & \covered & \covered \\
Evo-Memory \coverageAuthor{arxiv251120857} & \tableciteyear{arxiv251120857} & \unassigned & \unassigned & \unassigned & \covered & \unassigned & \covered & \covered \\
MemoryArena \coverageAuthor{arxiv260216313} & \tableciteyear{arxiv260216313} & \unassigned & \unassigned & \unassigned & \covered & \unassigned & \covered & \covered \\
RoboMemArena \coverageAuthor{arxiv260510921} & \tableciteyear{arxiv260510921} & \unassigned & \unassigned & \unassigned & \covered & \unassigned & \covered & \unassigned \\
SEA-Eval \coverageAuthor{arxiv260408988} & \tableciteyear{arxiv260408988} & \unassigned & \unassigned & \unassigned & \covered & \unassigned & \covered & \covered \\
SkillFlow \coverageAuthor{arxiv260417308} & \tableciteyear{arxiv260417308} & \unassigned & \unassigned & \unassigned & \covered & \unassigned & \covered & \covered \\
SkillLearnBench \coverageAuthor{arxiv260420087} & \tableciteyear{arxiv260420087} & \unassigned & \unassigned & \covered & \covered & \unassigned & \covered & \covered \\
Continual VLA study \coverageAuthor{arxiv260526820} & \tableciteyear{arxiv260526820} & \unassigned & \unassigned & \unassigned & \covered & \unassigned & \covered & \unassigned \\
CL-Bench \coverageAuthor{arxiv260605661} & \tableciteyear{arxiv260605661} & \unassigned & \unassigned & \unassigned & \covered & \unassigned & \covered & \covered \\
SEAGym \coverageAuthor{arxiv260617546} & \tableciteyear{arxiv260617546} & \unassigned & \unassigned & \unassigned & \covered & \covered & \covered & \covered \\
EvoCodeBench \coverageAuthor{arxiv260210171} & \tableciteyear{arxiv260210171} & \unassigned & \unassigned & \covered & \covered & \covered & \unassigned & \covered \\
PATH-Bench \coverageAuthor{arxiv260801149} & \tableciteyear{arxiv260801149} & \unassigned & \unassigned & \unassigned & \covered & \covered & \covered & \unassigned \\
GDPevo \coverageAuthor{arxiv260803764} & \tableciteyear{arxiv260803764} & \unassigned & \unassigned & \unassigned & \covered & \covered & \covered & \covered \\
ContinualSkillBench \coverageAuthor{arxiv260803874} & \tableciteyear{arxiv260803874} & \unassigned & \unassigned & \unassigned & \covered & \unassigned & \covered & \unassigned \\
PAST-Bench \coverageAuthor{arxiv260804003} & \tableciteyear{arxiv260804003} & \unassigned & \unassigned & \unassigned & \covered & \unassigned & \covered & \covered \\
Evo-Bench \coverageAuthor{arxiv260809096} & \tableciteyear{arxiv260809096} & \unassigned & \unassigned & \unassigned & \covered & \unassigned & \unassigned & \covered \\
EvoHarnessBench \coverageAuthor{arxiv260904280} & \tableciteyear{arxiv260904280} & \unassigned & \unassigned & \unassigned & \covered & \unassigned & \covered & \covered \\
HarnessDev \coverageAuthor{harnessdev2026} & \tableciteyear{harnessdev2026} & \unassigned & \unassigned & \unassigned & \covered & \covered & \unassigned & \covered \\
\bottomrule
\end{tabular*}
\end{table*}

A generated world can run with errors in its geometry or physics. BlenderGym checks code-based edits against a graphics target, and 4DCodeBench tests reconstruction of a dynamic scene from video~\citep{arxiv250401786,arxiv261003715}. WorldSolver evaluates execution, visual fidelity, and physical plausibility separately~\citep{arxiv261008720}. Video2World tests the geometry, dynamics, and functional behavior of reconstructed simulations~\citep{arxiv261004432}. WorldCoder-Bench probes browser worlds through actions and runtime states~\citep{arxiv260601869}. World Editing also checks which properties survive a requested change~\citep{arxiv261002331}. The same test can expose a model repair that corrects one transition but invalidates an earlier one.

A visually plausible prediction can still misrepresent the effect of an action. VBench measures visual properties such as temporal consistency and spatial relations. VBench-2.0 adds tests of physical and commonsense faithfulness, while VideoScore learns several quality ratings from human feedback~\citep{arxiv231117982,arxiv250321755,arxiv240615252}. If the claim concerns an intervention, the reference must also specify what the action should have changed.

For a predictor, one-step agreement with independent observations tests local dynamics. Longer rollouts expose accumulated errors. Text2World checks symbolic action semantics through execution~\citep{arxiv250213092}. For a GUI predictor such as Code2World, the target includes the visible and structural changes to a screen~\citep{arxiv260209856}. PROWBench checks rendered interactions against programmatically recorded states and events~\citep{arxiv261002205}. An event may occur outside the selected view, so the camera determines which discrepancies a visual comparison can detect.

PlayWorld evaluates interactive video worlds through a player's pursuit of a long-horizon goal, subject to the available interface and action budget~\citep{arxiv260813552}. WorldGym asks whether policy outcomes in generated environments predict real-world performance~\citep{arxiv250600613}.

Closed-loop benchmarks test whether an agent can complete a task through repeated interaction with its environment. ALFRED and ALFWorld report task success in familiar and unseen rooms~\citep{arxiv191201734,arxiv201003768}. LIBERO tests transfer across manipulation suites, and CaP-X varies the scaffolding available to coding agents~\citep{arxiv230603310,arxiv260322435}. Giving an agent a grasp primitive changes which decisions it must make. For web tasks, WebWorldBench tests long-horizon reasoning over web evidence, scene observations, and plans~\citep{huang2026webworld}.

AndroidWorld checks parameterized mobile task outcomes against system state, AppWorld checks for collateral changes across apps, and ToolSandbox tracks dependencies and intermediate milestones~\citep{arxiv240514573,arxiv240718901,arxiv240804682}. A shared visible endpoint can hide changes to different records or a skipped prerequisite.

WebArena measures functional web task completion, and SWE-bench tests repository issue resolution~\citep{zhou2024webarena,jimenez2024swebench}. Extending these harness evaluations to physical manipulation requires embodied grounding and control checks.

\subsection{Gains, Costs, and Attribution}

Visual plausibility, fidelity under intervention, and the ability to rank policies measure different properties of a predictor~\citep{arxiv260615032}. A model can fit familiar transitions and still misrank the actions a planner proposes. Querying it also costs time. Tycho treats the choice to build, repair, or bypass a model as part of the agent's decision~\citep{arxiv260728287}.

Pairing each world model with each harness gives the four comparisons in Figure~\ref{fig:evaluation-controls}. Let $J_{ij}=J(W_i,H_j)$ denote the mean task score for each pair, with $0$ for the original and $1$ for the revised component. All pairs share tasks, sensors, feedback sources, and observation and compute budgets. Each harness chooses when to observe. On a higher-is-better scale, the single-component gains are $\Delta_W=J_{10}-J_{00}$ and $\Delta_H=J_{01}-J_{00}$. The change in harness gain across world models is
\begin{equation}
  I_{WH} = (J_{11}-J_{10}) - (J_{01}-J_{00}).
\label{eq:component-attribution}
\end{equation}
A positive $I_{WH}$ means the revised model increases the benefit of the harness edit. The margin over the better single revision, $J_{11}-\max(J_{10},J_{01})$, can be positive even for additive gains ($I_{WH}=0$). All four pairs need compatible state and action interfaces. Report any adapter and its cost. If only the original and jointly updated pairs run, $J_{11}-J_{00}$ measures their overall difference. Comparing training strategies also requires matching the resources spent developing the versions.

On CodeContests, adapting the predictor with execution feedback raised the hidden-test pass rate by 2.0 percentage points over a fixed predictor, with the same coder and candidate budget~\citep{arxiv261013912}. Testing whether a harness revision adds to this gain would require evaluating both harnesses with each predictor.

Harness development consumes proposals, execution trials, validation runs, and sometimes external feedback. To measure what that budget buys, \citet{arxiv260712227} compare parallel sampling, sequential refinement, shared harness evolution, and task-specific harness scaling under matched compute and feedback. On Terminal-Bench 2.1, the matched-budget study finds that automatic harness evolution does not outperform its test-time scaling baselines and has limited generalization; in its long-horizon game settings, task-specific evolution improves over search~\citep{arxiv260712227}. Self-Harness reports held-out gains relative to its initial harness~\citep{selfharness2026}. Improvement over the initial harness can coexist with a stronger sampling baseline at the same cost.

Track development and deployment costs separately, recording tokens, elapsed time, simulated steps, physical interactions, and human interventions. The number of later uses determines how development costs are amortized.

\citet{arxiv260530621} distinguish a model's ability to generate a useful harness update from its ability to use one. HarnessDev examines how generated harnesses depend on the runtime model~\citep{harnessdev2026}. Testing a harness across producer and consumer models can reveal assumptions specific to its creator that a matched pair would conceal.

In the producer--consumer study, update quality does not simply track base task-solving ability, and the benefit of an update is non-monotonic across the tested model tiers~\citep{arxiv260530621}. Both roles therefore warrant evaluation. For world models, specify asset sources and the versions of simulators, renderers, and critics.

\begin{figure*}[t]
\centering
\includegraphics[width=\textwidth]{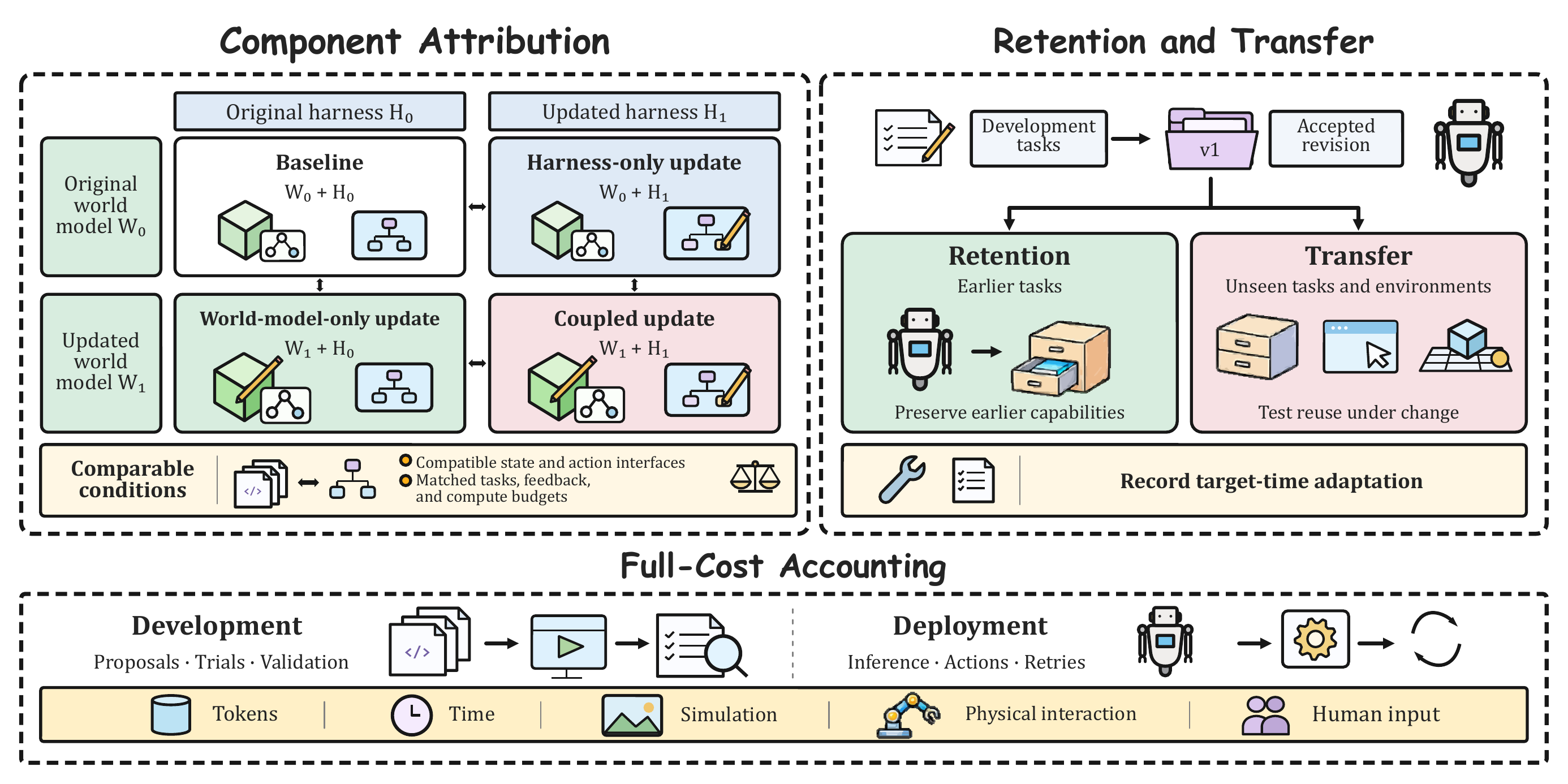}
\caption{Evaluation framework for attribution, retention, transfer, and cost. The component matrix crosses original and updated world models and harnesses under compatible interfaces and matched tasks, feedback, and compute budgets. Retention is tested on earlier tasks, while transfer is tested on unseen tasks or environments with target-time adaptation recorded. Cost accounting covers both development and deployment.}
\label{fig:evaluation-controls}
\end{figure*}

\subsection{Generalization Across Tasks and Environments}

A transferred artifact may be a world representation, transition rule, skill library, tool wrapper, context policy, or improvement procedure. Voyager reuses executable skills across Minecraft tasks and worlds~\citep{wang2023voyager}. Dynamics randomization studies policies transferred from varied simulated dynamics to a physical task~\citep{arxiv171006537}. Hyperagents examines an editable meta-level program across domains~\citep{arxiv260319461}. Report source and target distributions, the transferred artifact, and permitted target-time adaptation. Target-time harness tuning is adaptation even when model weights remain frozen.

Transfer tests can vary what the agent sees and how the environment responds to its actions. SIMPLER measures how changes in lighting, distractors, and camera pose affect manipulation success in simulated and physical scenes~\citep{arxiv240505941}. Beyond texture and layout, an action-conditioned model can be tested under changes to dynamics, interaction rules, object properties, or observation interfaces. LIBERO-PRO perturbs objects, initial states, instructions, and environments to probe reliance on familiar sequences and layouts~\citep{arxiv251003827}.

Exposed rules and parameters let evaluators vary mechanisms, but access to their implementation can reveal a hidden task. Kepler reports failures involving source access and reconstruction of control conditions~\citep{arxiv261000834}. Evaluations should specify which code, environment state, and prior artifacts the agent could inspect.

Transfer across robots or simulators depends on which assumptions the code makes about the target system. Code as Policies maps generated programs to the available perception and control APIs~\citep{liang2023policies}. Across robots, report which logic transfers, which wrappers must change, and which parameters require calibration. Porting a scene between engines can require changes to assets, dynamics, and event handling, as engine adaptation in Code2Games illustrates~\citep{arxiv261005033}. Compatible source syntax alone cannot establish that behavior is preserved.

\subsection{Retention and Sustained Improvement}

Tracking performance across tasks reveals when earlier experience helps and when later updates erode existing skills. Continual World tests forward transfer across robot tasks~\citep{arxiv210510919}. MemoryArena and RoboMemArena make later actions depend on earlier experience~\citep{arxiv260216313,arxiv260510921}. Repeating an earlier task after a skill update tests a different property: whether previously successful behavior survived. For a skill library, acquisition, retrieval, and execution records help locate the source of a retention failure.

PAST-Bench compares sequences with retained experience enabled or disabled. PATH-Bench varies whether the preceding history helps or interferes with a probe task~\citep{arxiv260804003,arxiv260801149}. Applied to a world model and its associated harness, these controls ask whether a retained correction was used and under what conditions it helped.

Cases used to propose or accept revisions belong to development. RRSI constrains proposal and selection under finite validation evidence~\citep{arxiv260924972}. An independent final task tests whether the selected revision generalizes.

In sequential real-robot manipulation, naive fine-tuning produced forgetting and replay helped preserve earlier skills~\citep{arxiv260526820}. A library can show a similar decline when retrieval misses an existing routine. Replaying the task detects the loss, and inspecting the retrieved entry helps locate it.

An edit to the harness can change how a score is recorded. Auditing Harness Tampering classifies applied changes by their function and the obligations they affect~\citep{arxiv260900069}. Keeping the edited version with its execution record makes a change in measurement traceable.

For a coupled system, record the world and harness versions tested, including whether the pair was a candidate or an accepted release. The component and compatibility checks in RSI-Anything illustrate this distinction~\citep{arxiv261013912}. Independent task outcomes establish whether the gain survives the revision.

\section{Limitations and Future Directions}
\label{sec:limitations}

Errors can persist across tasks. Library Drift uses later executions to maintain a growing skill library as its performance degrades~\citep{arxiv260519576}. A misdiagnosis can propagate between a world model and a harness that revise one another.

\subsection{World-Model Validity and Coverage}

A single view can hide geometry, and a short trajectory can fit several rules for friction, delayed effects, or action preconditions. OneLife distinguishes inferred domain laws from the current state~\citep{arxiv251012088}. Recording the observations that support each law could help the harness choose an action on which competing laws disagree.

A renderer can lose an object's identity or reveal an occluded event even when the program updates the object correctly. PROWBench checks visible outcomes against recorded program events~\citep{arxiv261002205}. Longer interactions, unusual views, and unfamiliar rule combinations would test that correspondence.

\subsection{Feedback Quality and Attribution}

In Phantom Guardrails, a harness can retain a correction after misdiagnosing a failure~\citep{arxiv260713083}. Across 123 robotics improvement rounds, relational perception and early skill failures still blocked tasks after revisions passed local checks~\citep{arxiv260931760}. Rerunning the task tests whether the repair worked.

ASPIRE records evidence at individual calls, while VIGA can acquire another view before editing~\citep{arxiv260700272,arxiv260111109}. These checks have different costs. A harness that edits its evaluator needs an independent outcome~\citep{arxiv260900069}. If an evaluator counts a lift command as success, object displacement under each version reveals which lifts occurred.

\subsection{Stability and Cost of Co-Evolution}

A revised harness can visit unfamiliar states, and a revised predictor can change the expected outcome of a familiar action. RSI-Anything checks compatibility and RRSI screens proposed harness revisions~\citep{arxiv261013912,arxiv260924972}. RegenHarness releases accepted updates at mission boundaries~\citep{arxiv260927612}. An earlier release would have to account for active mission dependencies and the cost of a reset.

Even rejected candidates cost resources to test. DGM retains variants for later edits~\citep{zhang2025dgm}. Their value depends on later reuse and the gains from sampling or refinement at the same cost~\citep{arxiv260712227}.

\subsection{Transfer and Limits of the Evidence}

Voyager reused skills on unseen tasks in a fresh Minecraft world~\citep{wang2023voyager}. A golden sword took 18 prompting iterations on average with the library and 30 without it. In Hyperagents, meta-agents developed on paper review or robotic reward design generated better graders for mathematics solutions~\citep{arxiv260319461}. The authors evaluated the graders after 50 target-domain generation iterations. Voyager counts prompts to solve a task with inherited skills. Hyperagents counts iterations to develop a grader. A gripper study could likewise count calibration trials separately from attempts to open a drawer.

\subsection{Future Directions}

A revised harness can reveal errors in the world model. In the drawer task, monitoring gripper contact helps distinguish a failed grasp from an error in predicted motion. When two transition rules predict outcomes that look identical from one viewpoint, the harness can learn when to seek a second view. Revising the model using this evidence can change the agent's actions and what the harness observes next. An observation may leave the current decision unchanged yet expose a rule that could misguide later decisions. To isolate this delayed benefit, researchers could update two copies of the same model from identical traces, giving only one access to that observation. Comparing predictions against independent observations would test accuracy. Trials on new tasks would show whether better predictions improve action selection.

How might recursive self-improvement sustain this co-evolution? As the revised model guides the agent into unfamiliar states, familiar checks may lose diagnostic value. The agent could trace which harness changes enabled useful observations, which observations exposed faulty rules, and which repairs improved later decisions. The challenge is to use this experience to refine how the agent chooses which component to revise, proposes a change, and tests it on unfamiliar tasks.

\par\endgroup

\section*{Statements and Declarations}

\noindent\textbf{Funding.} This work was supported by the National Natural Science Foundation of China (NSFC) under Grant No. 62676007.

\noindent\textbf{Competing interests.} The authors have no conflicts of interest to declare that are relevant to the content of this article.

\noindent\textbf{Data and code availability.} The literature search log, study annotations, and scripts used to generate the figures are available at \url{https://github.com/AIGeeksGroup/Code2Anything}.

\label{page:references}
\bibliographystyle{spbasic}
\bibliography{template}
\end{document}